%% file: sample_paper.tex
\documentclass[twoside]{article}

\usepackage[preprint]{aistats2027}
\usepackage{hyperref}
\usepackage[round]{natbib}

\usepackage{float}
\usepackage{placeins}
\usepackage{amsthm,amsmath,amssymb}
\usepackage{subfigure}
\usepackage{pgfplots}
\usepackage[capitalize,noabbrev]{cleveref}
\usepackage{multirow}

\newtheorem{theorem}{Theorem}

\newtheorem{proposition}{Proposition}

\usepackage{booktabs}
\usepackage{graphicx,makecell}
\usepackage{algorithmic}
\usepackage[ruled,vlined]{algorithm2e}
\usepackage{enumitem}
\usepackage{lmodern}

\definecolor{pastelblueold}{RGB}{56,146,236}
\definecolor{pastelblue}{RGB}{43,115,187}
\definecolor{pastelgreen}{RGB}{63,159,95}

\definecolor{oxfordblue}{HTML}{163A70}
\definecolor{softbluebg}{HTML}{EAF3FF}
\definecolor{deepviolet}{HTML}{4B2E83}
\definecolor{coolgraybg}{HTML}{F3F4F7}

\hypersetup{
  colorlinks=true,
  citecolor=pastelgreen,
  linkcolor=pastelblue,    
  urlcolor=pastelblue      
}

\newcommand{\AlgNameShort}{\textsc{\small{GDRGO}}\xspace}
\newcommand{\AlgNameDef}{\textbf{G}roup-\textbf{D}istributionally \textbf{R}obust \textbf{G}enerative \textbf{O}ptimization (\textsc{\small{GDRGO}})\xspace}

\begin{document}

\runningtitle{Diffusion Adaptation via Distributionally Robust Optimization}
\runningauthor{Wang, Karimi Mamaghan et al.}

%

%

\twocolumn[

\aistatstitle{Diffusion Adaptation Under Distribution Shifts via \\ Distributionally Robust Optimization}

\aistatsauthor{\mdseries
Zifan Wang\textsuperscript{1,*} \quad Amir Mohammad Karimi Mamaghan\textsuperscript{1,*} \\
Riccardo De Santi\textsuperscript{2} \quad Ya-Ping Hsieh\textsuperscript{3} \quad Stefan Bauer\textsuperscript{4,5} \\
Michael M Zavlanos\textsuperscript{6} \quad Andreas Krause\textsuperscript{2} \quad Karl H Johansson\textsuperscript{1}
}

\aistatsaddress{
\small \textsuperscript{1}KTH Royal Institute of Technology, Sweden \quad \textsuperscript{2}ETH Zurich, Switzerland \\
\small \textsuperscript{3}Institute of Statistical Science, Academia Sinica, Taiwan \\
\small \textsuperscript{4}Technical University of Munich, Germany \quad \textsuperscript{5}Helmholtz AI, Helmholtz Munich, Germany \\
\small \textsuperscript{6}Duke University, USA \\[2pt]
\small \textsuperscript{*}Equal contribution.
} ]

\begin{abstract}
Fine-tuning pretrained diffusion models to optimize downstream utilities is central to their real-world deployment. Existing fine-tuning methods typically optimize average performance under the training distribution but can be vulnerable to test-time distribution shifts.
We study shifts in group proportions, such as changes in the relative frequencies of text-prompt categories or protein-backbone classes. To address these shifts, we propose \AlgNameDef, which maximizes worst-case expected reward over a prescribed uncertainty set of group mixtures. 
Unlike prior approaches that alternate between group-weight estimation and model update, we derive an exact reformulation that decomposes \AlgNameShort into a lightweight group-weight optimization stage followed by a single fine-tuning stage with a specific reward. This decomposition allows to bypass repeated model evaluation to update adversarial group weights during fine-tuning, substantially improving computational efficiency.
Experiments on 2D illustrative settings, text-to-image generation with continuous diffusion models, and protein inverse folding with discrete diffusion models demonstrate the practical effectiveness of \AlgNameShort.

\end{abstract}

\input{1_intro}

\input{2_prelim}
\input{3_problem}

\input{4_algo}

\input{5_result}

\input{6_conclusion}

\subsection*{AI use statement}


In this work, we used generative AI tools for implementing methods.
We have not used generative AI tools for helping develop theoretical models or conceptual frameworks, formulating mathematical claims, providing critical ingredients for proving mathematical claims, assisting in the writing of proofs, designing or providing feedback on research  methodology or experiments, and interpreting results, and 
generating synthetic data sets, proposing or refining hypotheses, assisting with translation, cleaning and reformat dataset, supporting qualitative and thematic data analysis are not applicable to this work.
Additionally, we used generative AI tools for 
creating or editing code and polishing the paper to improve readability.
We have reviewed all AI-assisted work.
We verified the LLM-generated code tested its correctness.
We take responsibility for the final content of this work, including text, claims, or artifacts produced with the aid of generative AI.

\bibliography{ref}

\bibliographystyle{apalike}

\clearpage
\appendix
\thispagestyle{empty}

\onecolumn

\include{Appendix}

\end{document}

%% file: 1_intro.tex
\section{Introduction}

Diffusion models have become a powerful tool for generating complex objects, such as images and biological sequences~\citep{ho2020denoising,song2021score,wang2025finetuning}. While pre-training enables these models to capture rich data distributions, many downstream applications require more than reproduction of the training data: generated samples must exhibit desirable task-specific properties, such as high visual quality or protein fitness. Reward fine-tuning addresses this gap by adapting a pre-trained generator toward samples with higher values of a prescribed reward~\citep{black2024training,fan2023dpok,clark2024directly}. A widely used formulation is to maximize the expected reward while penalizing deviations from the pre-trained distribution through a Kullback–Leibler (KL) divergence. This KL-regularized formulation provides a principled foundation for reward-guided adaptation and underlies a range of fine-tuning methods for diffusion models~\citep{domingo2025adjoint,wang2025finetuning}.

Traditional reward-based fine-tuning maximizes expected reward under a fixed training distribution, which, however, may obscure poor performance on individual groups~\citep{sagawa2019distributionally,ramesh2024group}. Related limitations have been documented across diverse applications. In language modeling, training on a broad mixture of topics can degrade performance on a specific target domain~\citep{oren2019distributionally}. In protein inverse folding, performance varies significantly across protein lengths and target subsets~\citep{gao2023proteininvbench}. Poor performance on certain groups may have only a limited effect on the training average when those groups receive little weight. However, if the test distribution shifts towards these groups, the same weaknesses can substantially reduce overall performance. This vulnerability motivates group-robust fine-tuning that explicitly accounts for uncertainty in test-time group proportions.

In this paper, we propose \AlgNameDef, an efficient method for fine-tuning diffusion models under shifts in group proportions. 
Specifically, \AlgNameShort optimizes the worst-case reward over an uncertainty set of group mixtures defined by a KL-divergence ball, whose radius controls the degree of robustness. 
Our key theoretical result is a reformulation that decomposes \AlgNameShort into a finite-dimensional group weight optimization stage based on the pre-trained samples and a single fine-tuning stage with a specific reward. 
This decomposition eliminates the need for repeated model evaluation to update group weights during fine-tuning, and enables \AlgNameShort at a computational cost comparable to standard expected-reward fine-tuning. 
Given the optimal weights, the optimal conditional distribution takes a Boltzmann form and coincides with the solution of a standard KL-regularized fine-tuning problem under a group-weighted reward. 

Our main contributions are summarized as follows:
\begin{itemize}[topsep=0pt, itemsep=0pt, parsep=0pt, partopsep=0pt]
    \item 
    We formulate a KL-regularized group distributionally robust generative optimization problem to deal with test-time shifts in group proportions. We derive an exact reformulation as a finite-dimensional group-weight optimization problem.
    \item We propose \AlgNameShort, a two-stage fine-tuning algorithm consisting of a group-weight optimization stage and a single fine-tuning stage. We establish convergence guarantees for weight optimization and provide robustness guarantees under test-time group mixture shifts.
    \item We evaluate \AlgNameShort on illustrative 2D examples, text-to-image generation with continuous diffusion models, and protein inverse folding with discrete diffusion models. The results demonstrate that suitable robustness radius improves both worst-group and overall test performance relative to standard fine-tuning.
\end{itemize}

%% file: 2_prelim.tex
\section{Background}

\subsection{Diffusion Models}

Let $S\in\mathcal S$ denote a conditioning input and $X\in\mathcal X$ a generated output. For text-to-image generation, $S$ represents a text prompt; for protein sequence design, $S$ may specify a target backbone. Given $S$, a diffusion model generates $X$ by reversing a corruption process, starting from a simple noise distribution~\citep{ho2020denoising,song2021score}. In a discretized sampler, the trajectory law takes the form
\[
P_{\theta}(x_{0:N}\mid S)=\nu(x_N\mid S)\prod_{n=1}^{N}p_{\theta}(x_{n-1}\mid x_n,S),  X=x_0,
\]
where $\nu$ is the initial noise law and $\theta$ parameterizes the denoising transitions. Marginalizing the intermediate states gives the output distribution $p_{\theta}(\cdot\mid S)$. 
Continuous diffusion models operate on real-valued states, whereas discrete diffusion models evolve over categorical states~\citep{austin2021structured}. Our formulation operates directly on the output distribution and applies to both continuous and discrete diffusion models without requiring a particular neural architecture.

\subsection{Entropy-Regularized Generative Optimization}
\label{sec:background_go}

Consider a generative model $p^{\pi}(\cdot\mid S)\in\Delta(\mathcal X)$ that produces an output $X$ given a prompt or context $S$, where $\Delta(\mathcal X)$ denotes the set of probability distributions on $\mathcal X$. We write $\mu$ for the nominal prompt distribution.
Assume that the model is pre-trained, and can generate samples from the distribution $p^{\mathrm{pre}}(\cdot\mid S)$ for each prompt $S$.
Given a reward function $r:\mathcal X\times\mathcal S\to\mathbb R$ that scores samples, the goal of fine-tuning is to learn a new sampling distribution that increases the reward while remaining close to $p^{\mathrm{pre}}$.

A widely used objective is entropy-regularized reward maximization \citep{uehara2024fine}
\begin{equation}
    \max_{p^{\pi}}
        \mathbb E_{S\sim\mu}
        \mathbb E_{X\sim p^{\pi}(\cdot\mid S)}[r(X,S)]
        -\alpha \mathrm{KL}_{\mu}(p^\pi\|p^{\mathrm{pre}})
    ,
    \label{eq:background_nominal_go}
\end{equation}
where $\alpha>0$ controls the deviation from the pre-trained model, and $\mathrm{KL}_{\mu}(p^\pi\|p^{\mathrm{pre}})$ is the KL divergence averaged over nominal inputs defined as 
\begin{align}\label{eq:kl_def}
    \mathrm{KL}_{\mu}(p\|p^{\mathrm{pre}})
    :=\mathbb E_{S\sim\mu}\!\left[
        D_{\mathrm{KL}}\!\left(p(\cdot\mid S)\|p^{\mathrm{pre}}(\cdot\mid S)\right)
    \right].
\end{align}
Throughout the paper, we assume that the set of admissible policies induces a space of probability distributions $\mathcal{P} = \{p^{\pi}\}$ that is convex and compact. Suppose the relevant exponential moments and expectations are finite.
The variational identity \citep{10.1093/acprof:oso/9780199535255.001.0001} gives 
\begin{align}
    &\sup_{p^{\pi}}\left\{
        \mathbb E_{S\sim\mu}
        \mathbb E_{X\sim p^{\pi}(\cdot\mid S)}[r(X,S)]
        -\alpha \mathrm{KL}_{\mu}(p^{\pi}\|p^{\mathrm{pre}})
    \right\} \nonumber \\
    &=\alpha\mathbb E_{S\sim\mu}[\log Z(S)],
\end{align}
where the normalizer and optimal conditional distribution are 
$Z(S)
    :=\mathbb E_{X\sim p^{\mathrm{pre}}(\cdot\mid S)}
        \left[\exp\!\left(\frac{r(X,S)}{\alpha}\right)\right],$  $p^\star(X\mid S) 
    =\frac{
        p^{\mathrm{pre}}(X\mid S)
        \exp\!\left(r(X,S)/\alpha\right)
    }{Z(S)}$, respectively.

\subsection{Group Distributionally Robust Optimization}
\label{sec:background_group_dro}

Suppose data are drawn from a mixture of prescribed group distributions $P_1,\ldots,P_G$, with nominal proportions $w^0\in\Delta_G$, where $\Delta_G:=\{w\in\mathbb R_+^G:\sum_gw_g=1\}$. For loss $\ell(\theta,z)$, let $L_g(\theta):=\mathbb E_{Z\sim P_g}[\ell(\theta,Z)]$. Given a nonempty compact set $\mathcal W\subseteq\Delta_G$, group distributionally robust optimization (DRO) ~\citep{mohri2019agnostic,sagawa2019distributionally} uses the uncertainty set $\mathcal Q:=\{\sum_gw_gP_g:w\in\mathcal W\}$ and solves
\begin{equation}
    \min_{\theta}\sup_{Q\in\mathcal Q}\mathbb E_{Z\sim Q}[\ell(\theta,Z)]
    =\min_{\theta}\max_{w\in\mathcal W}\sum_{g=1}^{G}w_gL_g(\theta).
    \label{eq:background_group_dro}
\end{equation}
Taking $\mathcal W=\Delta_G$ gives $\max_gL_g(\theta)$; taking $\mathcal W=\{w^0\}$ recovers the standard objective. An intermediate choice is $\mathcal W_{\mathrm{KL}}(\epsilon):=\{w\in\Delta_G:D_{\mathrm{KL}}(w\|w^0)\le\epsilon\}$, with $w_g^0>0$ and $\epsilon\ge0$, which restricts changes in group proportions.

%% file: 3_problem.tex
\section{Group Distributionally Robust Generative Optimization}
\label{sec:problem}

We consider the practically relevant setting where we have a pre-trained conditional generative model $p(\cdot|s) \in \Delta(\mathcal{X})$, that generates an output given a prompt $s\in \mathcal{S} $. Assume there is a reward function $r:\mathcal X\times\mathcal S\to\mathbb R$ that scores samples, and our goal is to fine-tune the pre-trained model so that it generates samples with high rewards. 
While the standard objective in \eqref{eq:background_nominal_go} maximizes the average reward across the entire prompt distribution $\mu$, it does not account for potential performance disparities across different groups or subsets of prompts.

To formalize the groups, we assume a measurable group map $\mathcal{G}: \mathcal{S} \rightarrow [G]$ that assigns each prompt to one of $G$ discrete groups. We define the natural proportion of each group under the prompt distribution as $w_{g}^{0} := \mathbb{P}_{S\sim\mu}(\mathcal{G}(S) = g)$, which we assume to be strictly positive ($w_{g}^{0} > 0$) for all $g \in [G]$. The prompt distribution conditioned on a specific group is denoted by $\mu_{g}(\cdot) := \mu(\cdot|\mathcal{G}(S) = g)$. We can then express the marginal distribution $\mu$ as a mixture of these conditional distributions 
\begin{align}
    &\mu(S) = \sum_{g=1}^G \mu(S, \mathcal{G}(S) = g) \nonumber \\
    &= \sum_{g=1}^G \mu(S|\mathcal{G}(S) = g )   
    \mathbb{P}_{\mu} (\mathcal{G}(S) = g) 
    = \sum_{g=1}^G w_g^0  \mu_g(S) \nonumber
\end{align}
For each group $g$, we define its reward performance 
$$R_{g}(p) := \mathbb{E}_{S\sim\mu_{g}}\mathbb{E}_{X\sim p(\cdot|S)}[r(X,S)].$$
Let $\Delta_G:=\{w\in\mathbb R_+^G:\sum_{g=1}^G w_g=1\}$ denote the probability simplex, and define
$
R(p,w):=\sum_{g=1}^G w_g R_g(p).
$

To optimize the worst-group performance, we consider the objective $\min_{g\in [G]} R_g(p)$, which is equivalent to $\min_{w\in\Delta_G} R(p,w)$ since the minimum of finitely many numbers equals the minimum of their convex combinations over the simplex. In practice, however, optimizing against the whole search space of $w\in\Delta_G$ can make the trained model overly conservative. To control the degree of robustness, we consider the following problem 
\begin{align}\label{eq:problem}
    \max_p \min_{w\in \mathcal{W}_{KL}(\epsilon)}\Big\{ \sum_{g=1}^G w_g R_g(p)-\alpha\,{\mathrm{KL}}_{\mu}(p\|p^{\mathrm{pre}}) \Big\}.
\end{align}
where the feasible set $\mathcal{W}_{KL}(\epsilon) := \{w \in \Delta_{G} : KL(w||w^{0}) \le \epsilon\}$ is a KL-divergence ball around the original group distribution $w^{0}$, and ${\mathrm{KL}}_{\mu}(p\|p^{\mathrm{pre}})$ defined in \eqref{eq:kl_def} controls the deviation to the pre-trained distribution. The parameter $\epsilon$ controls the degree of robustness to test-time shifts in group mixtures.
When the parameter $\epsilon$ is sufficiently large, $\mathcal W_{\mathrm{KL}}(\epsilon) = \Delta_G$, and in this case, \AlgNameShort reduces to the worst-group optimization $\max_p \min_{g\in [G]} R_g(p) -\alpha\,{\mathrm{KL}}_{\mu}(p\|p^{\mathrm{pre}})$.

\subsection{Reformulation}
Solving \eqref{eq:problem} is challenging because it involves a minimum over a set of group mixtures, coupled with an infinite-dimensional maximization over the generative distribution space $p$. In this section, we show that this problem can be reformulated as a tractable convex minimization problem.

To connect the group-level weight vector $w$ to the prompt level, define the prompt-dependent scalar
$\rho_w(S):=\frac{w_{\mathcal G(S)}}{w_{\mathcal G(S)}^0}.$
Then, we can rewrite $R(p,w)$ as 
$R(p,w) = \mathbb{E}_{S\sim\mu}\mathbb{E}_{X\sim p(\cdot|S)}[\tilde{r}_{w}(X,S)]$,
where we define the pseudo-reward $\tilde r_w(X,S):=\rho_w(S)\,r(X,S).$ In what follows, we present our main theoretical result.


\begin{theorem}\label{thm:reformulation}
Assume that \( |r(X,S)| \leq \overline{r}\) for all \((X,S)\). Then, \eqref{eq:problem} admits the equivalent reformulation:
\begin{align}
    \min_{w\in \mathcal{W}_{KL}(\epsilon)} V(w),
\end{align}
where $V(w)  := \alpha \mathbb{E}_{S\sim\mu} \left[ \log \mathbb{E}_{X\sim p^{pre}(\cdot|S)} \exp\left( \frac{ \tilde{r}_w(X,S)}{\alpha}  \right) \right]$.
Furthermore, for the optimal mixture weights $w^{*} = \arg\min_{w\in \mathcal{W}_{KL}(\epsilon)} V(w)$, the optimal distribution $p^{*}$ maximizing \eqref{eq:problem} is given by $p^{*}(X|S) = \frac{p^{pre}(X|S) \exp\left( \frac{\tilde{r}_{w^*}(X,S)}{\alpha} \right)}{Z_{w^{*}}(S)}$,
where $Z_{w}(S) := \mathbb{E}_{X\sim p^{pre}(\cdot|S)}\left[\exp\left(\frac{\tilde{r}_{w^*}(X,S)}{\alpha} \right)\right]$.
\end{theorem}

Theorem~\ref{thm:reformulation} reduces the original infinite-dimensional max--min problem to a finite-dimensional convex optimization problem. The role of the policy optimization is made explicit: for any fixed mixture $w$, the optimal conditional policy is an exponential tilt of the reference model with pseudo-reward $\tilde r_w$.

%% file: 4_algo.tex
\subsection{Algorithm}

\begin{algorithm}[t]
\caption{Group Distributionally Robust Generative Optimization}
\label{alg:group-drgo}
\begin{algorithmic}[1]
\REQUIRE Pretrained model $p^{\mathrm{pre}}$, reward $r(x,s)$, group map $G(\cdot)$, regularization parameter $\alpha$, feasible set $\mathcal W_{\mathrm{KL}}(\epsilon)$
\STATE \textbf{\textit{// Stage 1: Optimal Weight Optimization}}
\STATE Initialize $w^{(0)} \in W$
\FOR{$t=0,\dots,T-1$}
\STATE For each $g\in[G]$, use finite samples to estimate $\partial V(w^{(t)})/\partial w_g$
\STATE For each $g\in[G]$, use the gradient estimate to perform mirror descent 
\STATE Project the weight onto the feasible set $\mathcal W_{\mathrm{KL}}(\epsilon)$ to obtain $w^{(t+1)}$
\ENDFOR
\STATE Output $\widehat w = \frac{1}{T}\sum_{t=1}^T w^{(t)}$
\STATE \textbf{\textit{// Stage 2: Single Fine-Tuning Step}}
\STATE Define the prompt-dependent scaling $\rho_{\widehat w}(s) = \frac{\widehat w_{G(s)}}{w_{G(s)}^0}$
\STATE Define the pseudo-reward $\widetilde r_{\widehat w}(x,s) = \rho_{\widehat w}(s)\,r(x,s)$
\STATE Fine-tune $p^{\mathrm{pre}}$ once using pseudo-reward $\widetilde r_{\widehat w}$ to obtain $p_\theta$
\ENSURE Final robust model $p_\theta$ and estimated optimal mixture weights $\widehat w$
\end{algorithmic}
\end{algorithm}

\looseness -1 Theorem~\ref{thm:reformulation} reduces \eqref{eq:problem} to a finite-dimensional problem over group weights, and shows that for any fixed $w$ the optimal policy is an exponential tilt of $p^{\mathrm{pre}}$ under the pseudo-reward $\widetilde r_w$.
This suggests a two-stage procedure: first compute $w^\ast$ by minimizing $V$, then run a single KL-regularized fine-tuning with the pseudo-reward $\widetilde r_{w^\ast}$.
We begin with the structural properties of $V$ that make the first stage tractable.

\begin{theorem}\label{thm:V:property}
$V(w)$ is convex in $w$. If
$\mu\big(\{S:\,G(S)=g,\ \mathrm{Var}_{X\sim p^{\mathrm{pre}}(\cdot\mid S)}[r(X,S)]>0\}\big)>0,$
then \(V\) is strictly convex in the coordinate \(w_g\). Moreover, \(V\) is continuously differentiable on the relative interior of \(\Delta_G\), and for each \(g\in[G]\), $\frac{\partial V(w)}{\partial w_g}
=
\mathbb E_{S\sim\mu_g}\mathbb E_{X\sim p_w^*(\cdot\mid S)}[r(X,S)]
=
R_g(p_w^*),$
where $p^{*}_w(\cdot|S) \propto p^{pre}(\cdot|S) \exp\left( \frac{\tilde{r}_{w}(\cdot,S)}{\alpha} \right)$.
\end{theorem}

\looseness -1 Theorem~\ref{thm:V:property} has a natural game-theoretic reading: the partial derivative of $V$ with respect to $w_g$ is the reward that group $g$ attains under the policy that best responds to $w$. Descending on $V$ therefore shifts weight toward groups that remain poorly served even after tilting. Moreover, the gradient depends on the
fine-tuned policy only through an exponential reweighting of $p^{\mathrm{pre}}$,
so it can be estimated without training any model. 
Now we are ready to present our \AlgNameShort in Algorithm~\ref{alg:group-drgo}.

\textbf{Stage 1: Optimal weight optimization.}~
Stage~1 solves the convex problem $\min_{w\in \mathcal W_{\mathrm{KL}}(\epsilon)}V(w)$ by stochastic mirror descent. From Theorem~\ref{thm:V:property}, the $g$-th gradient coordinate equals the group-wise expected reward under the tilted policy $p_w^*$. 
Since $p_w^*$ is available only implicitly, we estimate this quantity by self-normalized importance sampling from $p^{\mathrm{pre}}(\cdot\mid s)$: samples drawn from the pretrained model are reweighted in proportion to $\exp(\rho_w(s)\,r(x,s)/\alpha)$. 
These samples from $p_w^*$ are then used to construct the gradient estimate. Then, we perform mirror descent and projection of the weight onto the feasible set $\mathcal W_{\mathrm{KL}}(\epsilon)$. After $T$ iterations, we set the output of Stage~1 to be the averaged iterate
$
\widehat w=\frac{1}{T}\sum_{t=1}^T w^{(t)},
$
which serves as our estimate of the optimal worst-case group mixture. The detailed procedure is provided in Algorithm~\ref{alg:gdrgo}.

\textbf{Stage 2: Single Fine-Tuning.}~
With $\widehat w$ fixed, the robust objective reduces to standard KL-regularized fine-tuning with the pseudo-reward $\widetilde r_{\widehat w}(x,s) = \rho_{\widehat w}(s)\,r(x,s)$, which rescales the reward of each prompt by the ratio of its group's robust weight to its nominal weight. By Theorem~\ref{thm:reformulation}, the target of this run is
$p_{\widehat w}^\ast(x\mid s)\;\propto\; p^{\mathrm{pre}}(x\mid s)\, \exp\!\big(\widetilde r_{\widehat w}(x,s)/\alpha\big),$ which coincides with the robust optimum $p^\ast$ when $\widehat w = w^\ast$.
In practice, the constructed pseudo-reward is then used by a fine-tuning solver, such as DiffusionNFT \citep{zheng2026diffusionnft}, to update the diffusion model. 

\section{Theoretical Analysis}
In this section, we provide theoretical analysis for \AlgNameShort, including convergence guarantee for the group-weight optimization in stage 1, sensitivity analysis of the optimal distribution with respect to approximated group weights, and robustness certificate under shifts in group mixtures.

\subsection{Convergence of stage 1}
The objective of group weight optimization in stage 1 is convex as shown by Theorem~\ref{thm:V:property}, which ensures a well-behaved optimization landscape. However, a practical challenge is that the gradient estimate is biased since $p^*_w$ can be approximated with finite samples. Despite this bias, we establish the convergence guarantees under some conditions, which are provided in the following proposition.

\begin{proposition}\label{prop:convergence:stage1}
Assume that $|r(x,s)|\leq \bar r$ and $w_g^0>0$ for every group $g\in[G]$. At each Stage-1 iteration, estimate each prompt-level tilted reward using $M$ i.i.d.\ samples from $p^{\mathrm{pre}}(\cdot\mid s)$. Then, with an appropriate step size,
the averaged iterate $\widehat w_T$ produced by stochastic mirror descent satisfies $\mathbb E[V(\widehat w_T)]-\min_{w\in\mathcal W}V(w)=O\!\left(\frac{1}{\sqrt{T}}+\frac{1}{M}\right).$
\end{proposition}

Proposition~\ref{prop:convergence:stage1} shows that stage 1 provides a reliable solution of the optimal weight as the number of samples $M \rightarrow \infty$ and the optimization steps $T \rightarrow \infty$. Importantly, this convergence guarantee only requires sampling and reward evaluation from the pretrained model and does not involve any model fine-tuning during Stage~1.

\subsection{Sensitivity analysis}

Stage~1 computes an approximation $\hat w$ of the optimal robust mixture $w^*$. Since the Stage~2 target distribution depends on these weights through the group-dependent exponential tilt, it is natural to ask how errors in $\hat w$ propagate to the resulting target distribution. The following result shows that this dependence is stable: the divergence from the ideal robust target is controlled quadratically by the Stage~1 weight-estimation error.

\begin{proposition}\label{prop:sensitivity}
Assume that $|r(x,s)| \leq \overline{r}$ for all $(x,s)$. 
Let $p^*:=p_{w^*}^*$ and $\hat p:=p_{\hat w}^*$, where $w^*$ is the optimal minmizer of $V(w)$, and $\hat w$ is the estimated value.
Then, $\mathrm{KL}_{\mu}(\hat p\|p^*)\le\frac{2\overline{r}^2}{\alpha^2}\sum_{g=1}^G \frac{(\hat w_g-w_g^*)^2}{w_g^0}.$
\end{proposition}

Proposition~\ref{prop:sensitivity} shows that Stage~1 estimation errors propagate smoothly to the ideal target distribution used in Stage~2. In particular, the KL divergence is quadratic in the weighted error between $\hat w$ and $w^*$. The factor $1/w_g^0$ indicates that errors on rare groups can have a larger effect, since the corresponding reward scaling $w_g/w_g^0$ is more sensitive to changes in $w_g$. The dependence on $1/\alpha$ further reflects that stronger exponential tilting, corresponding to smaller KL regularization $\alpha$, makes the target distribution more sensitive to weight estimation errors.

\subsection{Robustness to Test-Time Group Shifts}
A centrol motivation for \AlgNameShort is robustness to changes in group porportions between training and testing. Let $w^{\mathrm{te}}\in\Delta_G$ denote the unknown test-time mixture, so that the corresponding prompt distribution is
so that the corresponding prompt distribution is $\mu^{\mathrm{te}}= \sum_{g=1}^G w_g^{\mathrm{te}}\mu_g .$
In what follows, we show that \AlgNameShort provides a performance certificate for such test-time distribution shifts.


\begin{proposition}[Robustness under group-mixture shifts]
\label{prop:robust}
Let $\mathcal L(p,w):=R(p,w)-\alpha\,\mathrm{KL}_{\mu}(p\|p^{\mathrm{pre}}),$ and $\mathcal L_{\mathrm{rob}}^\star:=\max_p\min_{w\in\mathcal W_{\mathrm{KL}}(\epsilon)}\mathcal L(p,w).$
Let $p^\star$ be an optimizer of the robust problem. Then, for every
test-time mixture
$w^{\mathrm{te}}\in\mathcal W_{\mathrm{KL}}(\epsilon)$, $R(p^\star,w^{\mathrm{te}})
    -
    \alpha\,\mathrm{KL}_{\mu}
    (p^\star\|p^{\mathrm{pre}})
    \geq
    \mathcal L_{\mathrm{rob}}^\star .$
\end{proposition}
\looseness -1 Proposition~\ref{prop:robust} gives a direct robust interpretation of the \AlgNameShort objective. The model obtained by \AlgNameShort provides a uniform performance certificate over all test-time mixtures in $\mathcal W_{\mathrm{KL}}(\epsilon)$. This guarantee is obtained by optimizing against the adversarial, i.e., least favorable, mixture within the uncertainty set. Consequently, for any unknown test-time mixture $w^{\mathrm{te}}\in\mathcal W_{\mathrm{KL}}(\epsilon)$, the resulting performance is guaranteed to be no worse than the certified robust value.


\section{Related Works}

\textbf{Fine-tuning diffusion models.}~
Reward-guided adaptation of pre-trained diffusion and flow models has been studied through reinforcement-learning approaches~\citep{black2024training,clark2024directly,wallace2024diffusion,wang2025finetuning} and stochastic optimal-control methods~\citep{domingo2025adjoint}. 
These solvers have also been adopted as subroutines to tackle fine-tuning problems beyond expected-reward maximization \citep{de2025flow,wang2026efficient,de2025provable}.
For example, \citet{de2025flow} and \citet{wang2026efficient} study optimizing the worst performance using conditional value at risk.
However, these methods optimize the performance under the training distribution, and are vulnerable to test-time distribution shifts. \AlgNameShort considers robustness to shifts in group proportions. Our reformulation reduces the robust objective to a standard reward-fine-tuning problem with a group-dependent pseudo-reward, allowing existing continuous- or discrete-diffusion fine-tuning methods to be used as subroutines.

\begin{figure*}[!t]
    \centering
    \includegraphics[width=1.0 \linewidth]{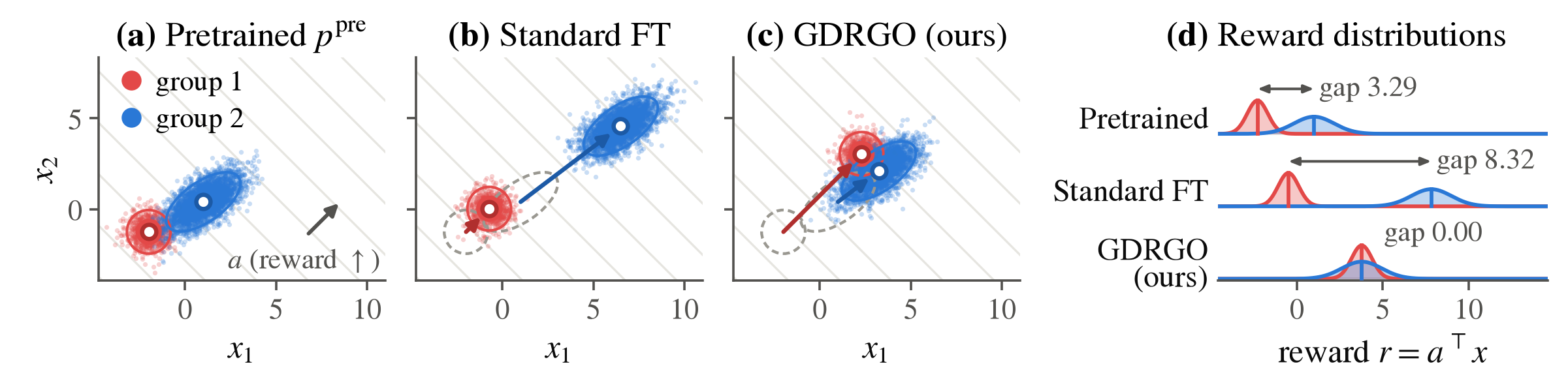}
    \vspace{-0.7cm}
    \caption{Illustration in the 2D example ($\mathcal{W}=\Delta_2$). \textbf{(a)}: Samples of the two groups from the pretrained model. \textbf{(b)}: Standard fine-tuning mostly moves Group~2. \textbf{(c)}: \AlgNameShort tilts Group~1 much more strongly. \textbf{(d)}: Reward distributions of each group before and after fine-tuning.}
    \label{fig:2d}
\end{figure*}

\textbf{Group robust optimization.}~
DRO addresses distribution shifts by optimizing against the worst-case distribution within a prescribed ambiguity set~\citep{mohajerin2018data,Kuhn_2025}.
Group DRO focuses on shifts in the mixture proportions of predefined groups, and has been widely studied in predictive tasks \citep{namkoong2016stochastic,mohri2019agnostic,sagawa2019distributionally}. Recent work also extends group robustness to generative settings  \citep{oren2019distributionally,sagawa2019distributionally,xie2023doremi,ramesh2024group,panaganti2026group} by alternating between group weight updates and model adaptation. For example, \citet{ramesh2024group} adaptively adjust the weights of each group based on the current model's performance to improve alignment across preference groups.
Applying analogous alternating schemes to reward-based diffusion fine-tuning requires tracking group rewards as the generator evolves, typically through repeated sampling and reward evaluation. This can incur substantial computational cost, particularly when sampling involves iterative denoising.
In contrast, we demonstrate that the alternating scheme can be bypassed, and our \AlgNameShort matches the efficiency comparable to the standard fine-tuning.

%% file: 5_result.tex
\section{Experiments}


We evaluate \AlgNameShort on a series of tasks: Illustrative 2D examples, high-dimensional text-to-image generation, and protein inverse folding.
In addition to standard nominal fine-tuning (\textbf{Standard FT}), we compare against several baselines. \textbf{Heuristic-freq} and \textbf{Heuristic-tilt} determine group weights heuristically based on the group frequencies and rewards in the training distribution, respectively. We also include \textbf{TFFT}, which targets the worst-performing $\beta\%$ of the reward distribution without explicitly using group information. Moreover, we include an alternating group DRO baseline that iteratively updates the group weights and the generative model, similar to the approach in \citep{ramesh2024group,panaganti2026group}, denoted by \textbf{AGDRO}. Full implementation details are provided in \cref{app:experimental_details}.





\subsection{Case study I: Illustrative 2D Example}
\label{sec:exp-2d}

We first evaluate \AlgNameShort on a controlled 2D problem that admits closed-form targets for both traditional and group distributionally robust fine-tuning, and visualizes how group imbalance interacts with KL-regularized fine-tuning.

Consider $\mathcal{X}=\mathbb{R}^2$ and two prompt groups $g\in\{1,2\}$ with nominal proportions $w^0=(0.2,0.8)$, so that Group~1 is the minority. The reference model is $p^{\mathrm{pre}}(\cdot\mid g)=\mathcal{N}(\mu_g,\Sigma_g)$ and the reward is linear, $r(x,g)=a^\top x$ with $\|a\|=1$. Because the reference is Gaussian and the reward is linear, the KL-regularized target $p^*_\rho(x\mid g)\propto p^{\mathrm{pre}}(x\mid g)\exp(\rho_g a^\top x/\alpha)$ is again Gaussian with the same covariance and a mean shifted by $(\rho_g/\alpha)\Sigma_g a$ (Appendix~\ref{app:2d_gaussian}). Its expected reward is $c_g+\rho_g q_g/\alpha$, where $c_g=a^\top\mu_g$ and $q_g=a^\top\Sigma_g a$.

Standard fine-tuning applies a uniform tilt $\rho=(1,1)$, so each group's reward gain $q_g/\alpha$, and its KL divergence from $p^{\mathrm{pre}}$, $q_g/(2\alpha^2)$, is proportional to its reward variance. In Figure~\ref{fig:2d} (b,d) the tilt therefore goes mostly to the high-variance majority Group~2 and the gap between the groups widens. \AlgNameShort instead minimizes $V(w)$ over $w\in\Delta_2$, which yields the group-dependent tilt $\rho^*=w^*/w^0=(3.37,0.41)$: the minority group is tilted more strongly and the majority group less (Figure~\ref{fig:2d}(c)). Since the stationarity condition of $V$ is $J_1(p^*_w)=J_2(p^*_w)$, the two expected rewards coincide exactly as shown in Figure~\ref{fig:2d}(d), and the worst-group reward rises from $-0.50$ under traditional fine-tuning to $3.77$.

\begin{figure}
    \centering
    \includegraphics[width=0.95\linewidth]{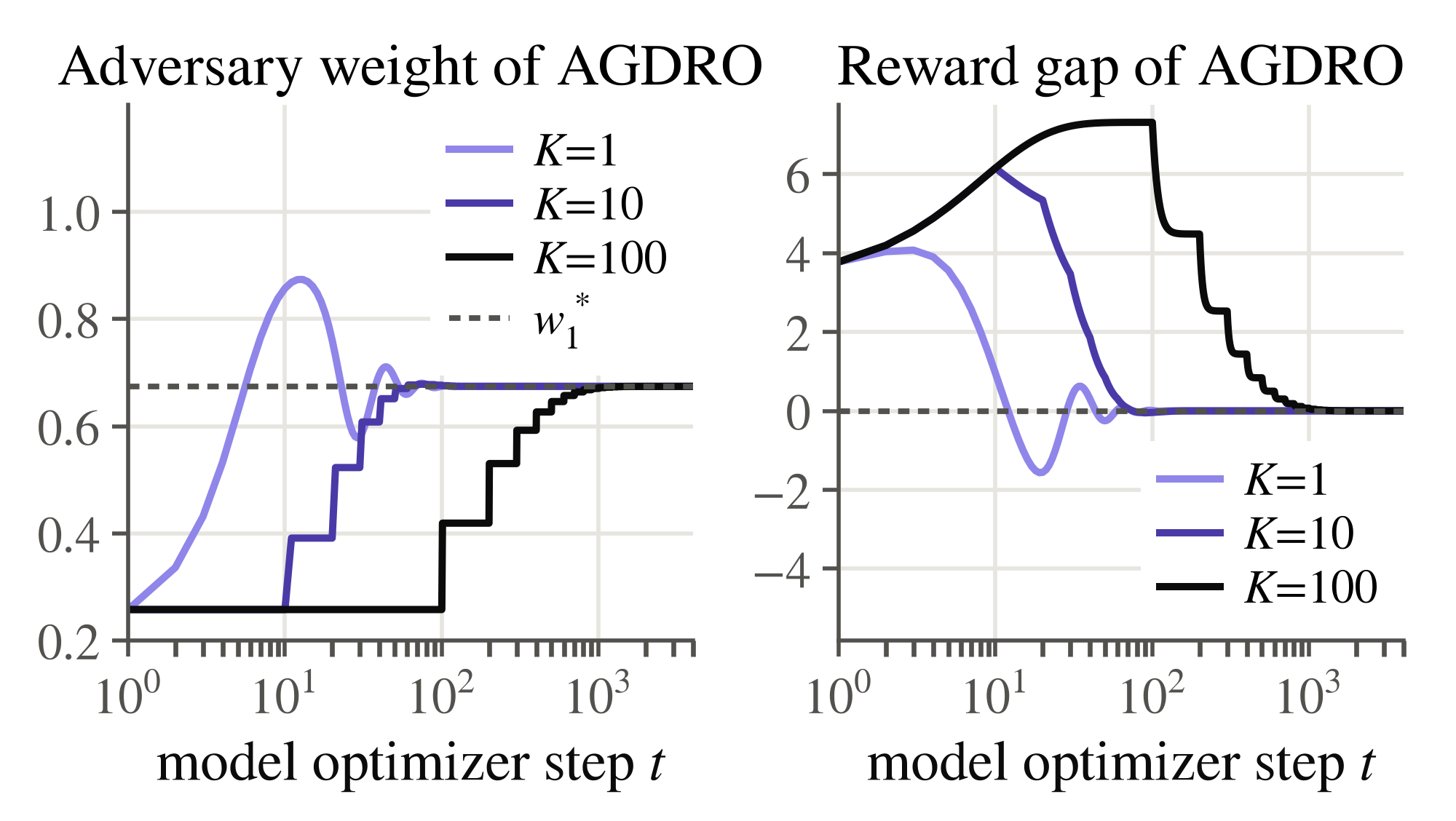}
    \vspace{-0.3cm}
    \caption{Evolution of adversary weight and reward gap of AGDRO. AGDRO updates the adversary weight every $K$ model optimization steps. For every $K$, the weight converges to the \AlgNameShort optimum $w_1^*$ and the reward gap to $0$.}
    \label{fig:2d:agdro}
\end{figure}

\begin{table*}[ht!]
    \centering
    \caption{
        Group-wise and aggregate rewards. All the methods are trained over 3 seeds. During evaluation, we generate 8 images for each prompt. 
        Heuristic-freq assigns group weights inversely proportional to
        their training sample counts. Heuristic-tilt-x (x=2,5) assigns group weights proportional to their exponential of negative reward.
        Group average denotes the unweighted mean across the seven groups.
        The highest value in each column is shown in bold. 
    }
    \label{tab:group_performance}
    \small
    \renewcommand{\arraystretch}{1.15}
    \setlength{\tabcolsep}{4pt}
    \resizebox{\textwidth}{!}{%
        \begin{tabular}{l*{10}{c}}
            \toprule
            \multirow{2}{*}{Method}
            & \multicolumn{7}{c}{Reward across seven groups}
            & \multirow{2}{*}{\makecell{Worst group\\reward}}
            & \multirow{2}{*}{\makecell{Group\\average}}
            & \multirow{2}{*}{\makecell{Overall\\average}} \\
            \cmidrule(lr){2-8}
            & \multicolumn{1}{c}{Abstract}
            & \multicolumn{1}{c}{Animal}
            & \multicolumn{1}{c}{Food}
            & \multicolumn{1}{c}{Human}
            & \multicolumn{1}{c}{Architecture}
            & \multicolumn{1}{c}{Landscape}
            & \multicolumn{1}{c}{Vehicle}
            & & & \\
            \midrule

            Pretrained
            & 0.148 & 0.282 & $-0.140$ & 0.289 & $-0.097$
            & 0.619 & 0.351 & $-0.140$ & 0.207 & 0.242$_{\pm 0.011}$ \\

            Standard FT
            & 0.526 & 0.704 & $-0.100$ & \textbf{0.897} & 0.236
            & 0.943 & 0.625 & $-0.100$ & 0.547 & 0.641$_{\pm 0.067}$ \\

            \addlinespace[3pt]
            Heuristic-freq
            & 0.440 & 0.611 & $-0.107$ & 0.642 & 0.245
            & 0.897 & 0.563 & $-0.107$ & 0.470 & 0.534$_{\pm 0.126}$ \\

            Heuristic-tilt-2
            & 0.475 & 0.627 & $-0.153$ & 0.688 & 0.194
            & 0.819 & 0.718 & $-0.153$ & 0.481 & 0.563$_{\pm 0.085}$ \\
            
            Heuristic-tilt-5
            & 0.519 & 0.651 & $-0.035$ & 0.763 & 0.286
            & 0.914 & \textbf{0.762} & $-0.035$ & 0.551 & 0.624$_{\pm 0.015}$ \\

            TFFT
            & 0.528 & 0.712 & $-0.062$ & 0.857 & \textbf{0.292}
            & 0.940 & 0.666 & $-0.062$ & 0.562 & 0.645$_{\pm 0.037}$ \\

            \addlinespace[3pt]
            AGDRO ($\epsilon=0.05$)
            & 0.535 & 0.665 & $-0.052$ & 0.875 & 0.251
            & \textbf{0.977} & 0.715 & $-0.052$ & 0.567 & 0.654$_{\pm 0.072}$ \\

            AGDRO ($\epsilon=0.1$)
            & 0.524 & 0.713 & $-0.015$ & 0.819 & 0.238
            & 0.906 & 0.671 & $-0.015$ & 0.551 & 0.629$_{\pm 0.057}$ \\

            \midrule
            \AlgNameShort ($\epsilon=0.05$)
            & \textbf{0.601} & \textbf{0.744} & $\mathbf{-0.008}$
            & 0.872 & 0.223 & 0.919 & 0.702
            & $\mathbf{-0.008}$ & \textbf{0.579} & \textbf{0.672}$_{\pm 0.042}$ \\

            \AlgNameShort ($\epsilon=0.1$)
            & 0.566 & 0.670 & $-0.039$ & 0.857 & 0.262
            & 0.936 & 0.774 & $-0.039$ & 0.575 & 0.664$_{\pm 0.060}$ \\

            \bottomrule
        \end{tabular}%
    }
\end{table*}

\textbf{Efficiency Discussion.}~
As a baseline, we evaluate AGDRO, which optimizes the same objective by alternating between a mirror-descent step on $w$ (using group rewards estimated from the current generator) and $K$ fine-tuning steps under the induced pseudo-reward. As shown in Figure~\ref{fig:2d:agdro}, for $K \in \{1, 10, 100\}$, the reward gap vanishes and $w$ converges to $w^*$, exactly matching the solution obtained by \AlgNameShort. These results confirm the validity of our method. Crucially, while AGDRO demands repeated fine-tuning runs, \AlgNameShort requires only a single fine-tuning run, yielding substantial computational savings.


\subsection{Case study II: Text-to-Image Generation}

\begin{figure}
    \centering
    \includegraphics[width=0.84\linewidth]{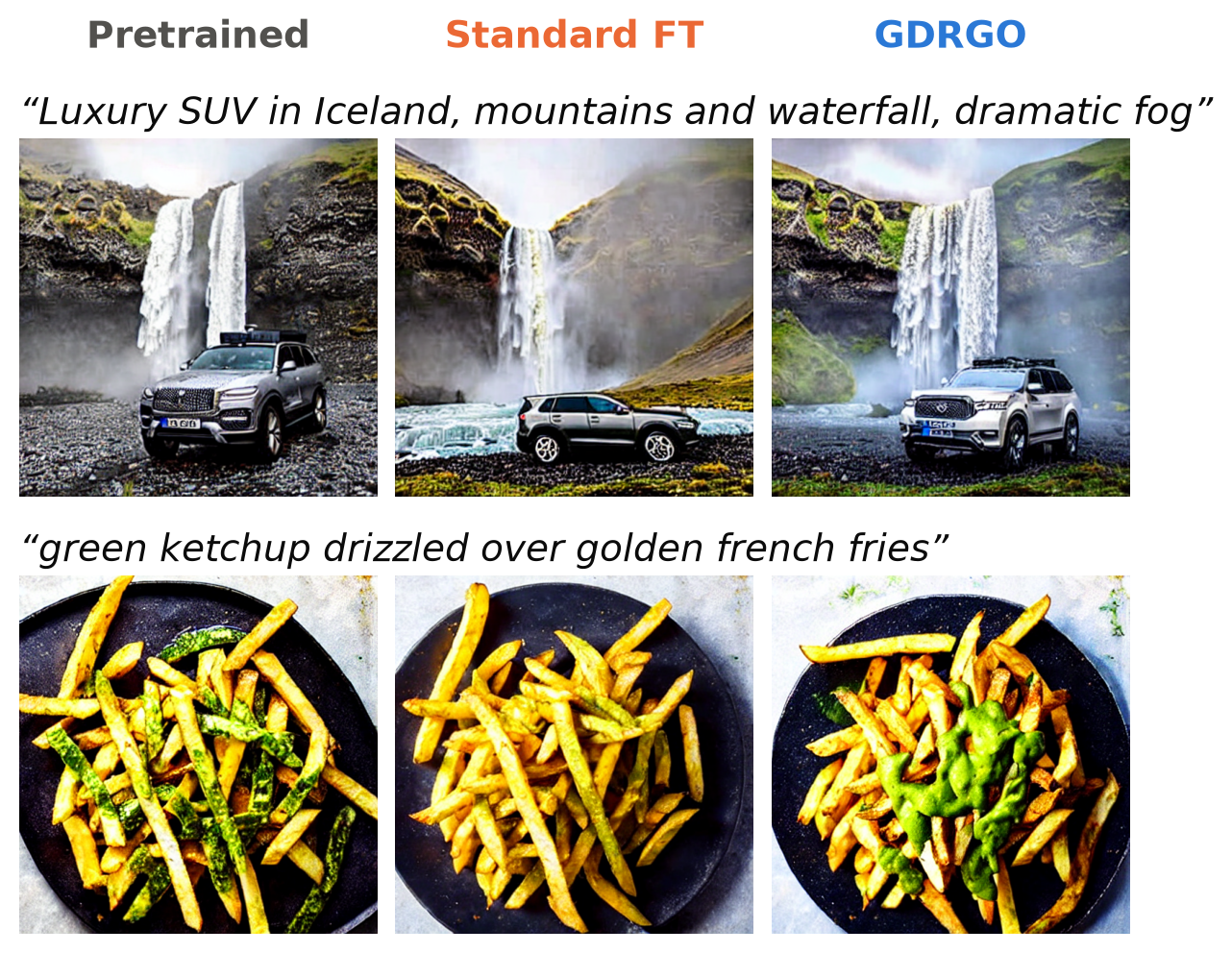}
    \caption{Qualitative comparison of generated image.}
    \label{fig:image:visual}
    \vspace{-0.8em}
\end{figure}


\begin{table*}[t]
    \centering
    \caption{
    Group-wise and aggregate rewards on protein inverse folding. All fine-tuned methods are trained over 10 seeds. During evaluation, we generate 10 sequences for each backbone. Heuristic-freq assigns group weights inversely proportional to their group's training sample count. Heuristic-tilt-$x$ ($x=1,2$) assigns group weights proportional to the exponential of negative reward. Group average denotes the unweighted mean across the two groups. The highest value in each column is shown in bold.
    }
    \label{tab:group_performance_ssbin_all10}
    \small
    \setlength{\tabcolsep}{4pt}
    \resizebox{0.8\textwidth}{!}{%
    \begin{tabular}{l*{5}{c}}
    \toprule
    \multirow{2}{*}{Method}
    & \multicolumn{2}{c}{Reward across two groups}
    & \multirow{2}{*}{\makecell{Worst group\\($\beta$-strands) reward}}
    & \multirow{2}{*}{\makecell{Group\\average}}
    & \multirow{2}{*}{\makecell{Overall\\average}} \\
    \cmidrule(lr){2-3}
    & \multicolumn{1}{c}{With $\beta$-strands}
    & \multicolumn{1}{c}{Helix-only}
    & & & \\
    \midrule
    Pretrained
    & $-0.728$ & $-0.095$ & $-0.728$ & $-0.412$
    & $-0.555_{\pm 0.024}$ \\

    Standard FT
    & 0.630 & 0.681 & 0.630 & 0.655
    & 0.644$_{\pm 0.108}$ \\

    \addlinespace[3pt]
    Heuristic-freq
    & 0.618 & 0.705 & 0.618 & 0.661
    & 0.642$_{\pm 0.069}$ \\

    Heuristic-tilt-1
    & 0.699 & \textbf{0.723} & 0.699 & 0.711
    & 0.706$_{\pm 0.176}$ \\

    Heuristic-tilt-2
    & 0.723 & 0.678 & 0.723 & 0.701
    & 0.711$_{\pm 0.051}$ \\

    \addlinespace[3pt]
    TFFT
    & 0.660 & 0.635 & 0.660 & 0.648
    & 0.653$_{\pm 0.092}$ \\

    \addlinespace[3pt]
    AGDRO ($\epsilon=0.05$)
    & 0.720 & 0.706 & 0.720 & 0.713
    & 0.716$_{\pm 0.136}$ \\

    AGDRO ($\epsilon=0.1$)
    & 0.707 & 0.633 & 0.707 & 0.670
    & 0.687$_{\pm 0.084}$ \\

    \midrule
    \AlgNameShort ($\epsilon=0.05$)
    & \textbf{0.818} & 0.653 & \textbf{0.818} & \textbf{0.736}
    & \textbf{0.773}$_{\pm 0.045}$ \\

    \AlgNameShort ($\epsilon=0.1$)
    & 0.728 & 0.663 & 0.728 & 0.696
    & 0.711$_{\pm 0.057}$ \\

    \bottomrule
    \end{tabular}%
    }
\end{table*}

To evaluate \AlgNameShort in real-world applications, we apply it to high-dimensional text-to-image generation using Stable-Diffusion v1-5 \citep{rombach2022high}. We employ ImageReward~\citep{xu2023imagereward} as the objective function, which is a general-purpose preference model trained on human feedback to quantify visual aesthetics and text-image alignment. We partition prompts into seven semantic groups using a keyword-based classifier: \texttt{animal}, \texttt{food}, \texttt{human}, \texttt{architecture}, \texttt {landscape}, \texttt{vehicle}, and \texttt{abstract}. 
The resulting training mixture is highly imbalanced: the \emph{human} group accounts for $37\%$ of the prompts, whereas \emph{food} and \emph{vehicle} each account for only about $4\%$.
All methods are fine-tuned using Adjoint Matching \citep{domingo2024adjoint}, with the same number of optimization steps and three training seeds. Additional experimental details are provided in Appendix~\ref{app:detail:image}.

Table~\ref{tab:group_performance} summarizes the group-wise and aggregate rewards. \AlgNameShort with $\epsilon=0.05$ attains the best worst-group reward (-0.008 versus -0.100 for standard fine-tuning), the best group average (0.579), and simultaneously the best overall reward (0.672). The gains come from assigning larger weights to several underrepresented and poorly performing groups. At the same time, down-weighting groups incurs only modest degradation. For instance, the reward of the \emph{human} group decreases only from $0.897$ to $0.872$.
Compared to the baselines, \AlgNameShort consistently outperforms the methods that assign heuristic group weights. TFFT, which targets low-reward samples irrespective of their group membership, achieves lower worst-group and average rewards, highlighting the benefit of explicitly accounting for group structure. We further compare against AGDRO.
At the same robustness radius $\epsilon$, AGDRO yields slightly lower performance while incurring a $13.5\%$ increase in wall-clock time relative to \AlgNameShort (\cref{fig:t2i-agdro}). This comparison illustrates the computational benefit of our decoupled formulation, which determines the group weights before fine-tuning and requires only a single model-adaptation stage.
Figure~\ref{fig:image:visual} furthermore shows two qualitative examples: on prompts from under-served groups, \AlgNameShort generates images consistent with the prompts while the baseline fails.

\begin{figure}[t]
    \includegraphics[width=0.8\linewidth]{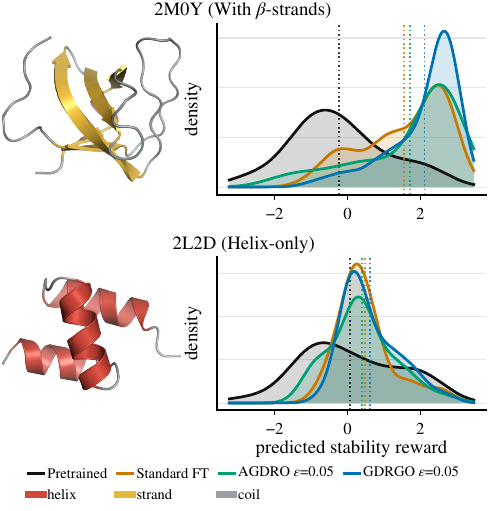}
    \caption{Two illustrative held-out backbones, one per group, with distributions of predicted stability rewards. For each method, we generate ten sequences per seed, giving 100 scores for each model.}
    \label{fig:backbone_examples}
    \vspace{-0.5em}
\end{figure}

\subsection{Case study III: Protein Sequence Design}

To further evaluate \AlgNameShort, we study protein inverse folding, where the goal is to design amino-acid sequences that fold into a specified three-dimensional backbone. We build on the protein-design setup of DRAKES \citep{wang2025drakes}, and use their pretrained discrete diffusion model and fine-tuning procedure on the Megascale benchmark \citep{tsuboyama2023megascale}. Fine-tuning optimizes a learned stability reward while penalizing deviation from the pretrained model. We group backbones into \emph{$\beta$-strand-containing} and \emph{helix-only} structures. This partition reflects different structural constraints: $\beta$-sheets connect separate sequence segments through inter-strand hydrogen bonds, whereas the defining hydrogen bonds of $\alpha$-helices are local \citep{kabsch1983dssp}. We select the group with $\beta$-strands as the worst group due to its lower reward under the pretrained model and standard fine-tuning, and keep it fixed across models. Following the original DRAKES recipe, we report group-wise and aggregate predicted stability using a separate evaluation oracle. \cref{app:protein_design} provides the full experimental details.

\cref{tab:group_performance_ssbin_all10} shows that \AlgNameShort with $\epsilon=0.05$ achieves the highest reward for the \textit{With $\beta$-strands} group and the highest group and overall rewards. Relative to standard fine-tuning, its reward for this group increases from 0.630 to 0.818 and its overall reward from 0.644 to 0.773, while \textit{helix-only} reward slightly decreases (0.653 versus 0.681). The gains are smaller at $\epsilon=0.1$. The reward distribution for two selected backbone examples in \cref{fig:backbone_examples} further illustrates this pattern: \AlgNameShort shifts the reward distribution toward higher values for the backbone with $\beta$-strands, while its distribution for the helix-only backbone remains close to those of the other fine-tuned methods. \cref{app:protein_additional} provides additional group-wise comparisons, distribution-shift results, and hyperparameter ablations. 

%% file: 6_conclusion.tex
\section{Conclusion}
We introduced \AlgNameShort for robust fine-tuning of diffusion models under shifts in group proportions. By exploiting the structure of KL-regularized generative optimization, we derived an exact reformulation that separates group-weight optimization from model adaptation. The resulting procedure estimates weights from pre-trained samples and then performs a single fine-tuning run with a group-dependent pseudo-reward. Experiments on synthetic examples, text-to-image generation, and protein inverse folding demonstrate that suitable robustness radii improve worst-group performance while also benefiting overall test performance. Future work includes extending the framework to distribution shifts beyond changes in group proportions.

\section*{Acknowledgments}

This work was partially supported by the Swedish Research Council Distinguished Professor Grant (2017-01078), Knut and Alice Wallenberg Foundation Wallenberg Scholar Grant, and Swedish Strategic Research Foundation SUCCESS Grant FUS21-0026. 
It is also funded by the Wallenberg AI, Autonomous Systems and Software Program (WASP), and by the Helmholtz Foundation Model Initiative, supported by the Helmholtz Association. 
Riccardo De Santi was supported in part by an ETH AI Center doctoral fellowship and a Google PhD Fellowship. The project has received funding from the Swiss National Science Foundation under NCCR Catalysis (grant number 180544 and 225147) and NCCR Automation (grant agreement 51NF40 180545), National Centres of Competence in Research funded by the Swiss National Science Foundation.
Computational resources were provided by the National Academic Infrastructure for Supercomputing in Sweden (NAISS) at C3SE, partially funded by the Swedish Research Council under Grant Agreement No. 2022-06725.
The authors also thank the Gauss Centre for Supercomputing e.V. (GCS) for providing computing time on the Supercomputer JUPITER at the Jülich Supercomputing Centre via the John von Neumann Institute for Computing. JUPITER is supported by the EuroHPC JU and GCS through funding by the European Commission, the German Federal Ministry of Research, Technology and Space, and the Ministry of Culture and Science of the State of North Rhine-Westphalia. The computations were also enabled by the Berzelius resource, provided by the Knut and Alice Wallenberg Foundation at the National Supercomputer Centre.

%% file: Appendix.tex
\section{Proofs for Group Distributionally Robust Generative Optimization}
\subsection{Proof of Theorem~\ref{thm:reformulation}}

Let
\[
\mathcal L(p,w):=J(p;w)-\alpha\,\mathrm{KL}_{\mu}(p\|p^{\mathrm{pre}}).
\]
Since \(w\mapsto \mathcal L(p,w)\) is linear and continuous, and \(p\mapsto \mathcal L(p,w)\) is concave because \(J(p;w)\) is linear in \(p\) and \(-\mathrm{KL}_{\mu}(p\|p^{\mathrm{pre}})\) is concave, Sion's minimax theorem yields
\[
\max_p\min_{w\in \mathcal{W}_{KL}(\epsilon)}\mathcal L(p,w)
=
\min_{w\in \mathcal{W}_{KL}(\epsilon)}\max_p\mathcal L(p,w).
\]

Fix \(w\in \mathcal{W}_{KL}(\epsilon)\). Since
\[
J(p;w)
=
\mathbb E_{S\sim\mu}\mathbb E_{X\sim p(\cdot\mid S)}
\big[\rho_w(S)\,r(X,S)\big],
\]
we may write
\[
\mathcal L(p,w)
=
\mathbb E_{S\sim\mu}\Big[
\mathbb E_{X\sim p(\cdot\mid S)}[\rho_w(S)\,r(X,S)]
-
\alpha\,\mathrm{KL}\!\big(p(\cdot\mid S)\,\|\,p^{\mathrm{pre}}(\cdot\mid S)\big)
\Big].
\]

For fixed $w$, define
$
\Phi_s(q)
:=
\mathbb E_{X\sim q}[\rho_w(s)r(X,s)]
-\alpha\,\mathrm{KL}\!\big(q\,\|\,p^{\mathrm{pre}}(\cdot\mid s)\big).
$
Then
$
\mathcal L(p,w)
=
\mathbb E_{S\sim\mu}\big[\Phi_S(p(\cdot\mid S))\big].
$
Since the optimization variable is the conditional policy $p(\cdot\mid s)$ for each $s$, and there is no constraint coupling $p(\cdot\mid s)$ across different prompts, the feasible set is the product set $\prod_s \mathcal P_s$, where $\mathcal P_s$ denotes the set of admissible distributions on $x$ for prompt $s$. Hence the maximization separates pointwise in $s$:
$
\max_p \mathcal L(p,w)
=
\mathbb E_{S\sim\mu}\Big[\max_{q\in\mathcal P_S}\Phi_S(q)\Big].
$
That is,
\begin{align}
    &\max_p  \mathbb E_{S\sim\mu}\Big[ \mathbb E_{X\sim p(\cdot\mid S)}[\rho_w(S)\,r(X,S)] - \alpha\,\mathrm{KL}\!\big(p(\cdot\mid S)\,\|\,p^{\mathrm{pre}}(\cdot\mid S)\big) \Big] \nonumber \\
    &= \mathbb E_{S\sim\mu} \max_{p(\cdot|s)} \Big[ \mathbb E_{X\sim p(\cdot\mid S)}[\rho_w(S)\,r(X,S)] - \alpha\,\mathrm{KL}\!\big(p(\cdot\mid S)\,\|\,p^{\mathrm{pre}}(\cdot\mid S)\big) \Big]
\end{align}

Define $\tilde{r}_w(x,s)=\rho_w(s)\,r(x,s).$
Then
\[
\sup_{q\ll p^{\mathrm{pre}}(\cdot\mid s)}
\left\{
\mathbb E_{X\sim q}[\tilde{r}_w(x,s)]
-
\alpha\,\mathrm{KL}\!\big(q\,\|\,p^{\mathrm{pre}}(\cdot\mid s)\big)
\right\}
=
\alpha\log
\mathbb E_{X\sim p^{\mathrm{pre}}(\cdot\mid s)}
\exp\!\left(\frac{\tilde{r}_w(x,s)}{\alpha}\right),
\]
by the Gibbs variational formula. The optimizer is
\[
q^*(x)
\propto
p^{\mathrm{pre}}(x\mid s)\exp\!\left(\frac{\tilde{r}_w(x,s)}{\alpha}\right),
\]
which is exactly
\[
p_w^*(x\mid s)
=
\frac{
p^{\mathrm{pre}}(x\mid s)\exp\!\left(\frac{\rho_w(s)}{\alpha}r(x,s)\right)
}{
\mathbb E_{X\sim p^{\mathrm{pre}}(\cdot\mid s)}
\exp\!\left(\frac{\rho_w(s)}{\alpha}r(X,s)\right)
}.
\]
Taking expectation over \(S\sim\mu\), we obtain
\[
\max_p \mathcal L(p,w)
=
\alpha\,\mathbb E_{S\sim\mu}\!\left[
\log \mathbb E_{X\sim p^{\mathrm{pre}}(\cdot\mid S)}
\exp\!\left(\frac{\rho_w(S)}{\alpha}r(X,S)\right)
\right]
=
V(w).
\]
Therefore,
\[
\max_p\min_{w\in \mathcal{W}_{KL}(\epsilon)}\mathcal L(p,w)
=
\min_{w\in \mathcal{W}_{KL}(\epsilon)}V(w).
\]
The proof is complete.

\subsection{Proof of Theorem~\ref{thm:V:property}}

Since \(G(S)=g\) almost surely under \(S\sim\mu_g\), \(V\) can be written as
\[
V(w)=\sum_{g=1}^G \phi_g(w_g),
\]
where
\[
\phi_g(u)
:=
\alpha w_g^0\,
\mathbb E_{S\sim\mu_g}\!\left[
\log
\mathbb E_{X\sim p^{\mathrm{pre}}(\cdot\mid S)}
\exp\!\left(\frac{u}{\alpha w_g^0}r(X,S)\right)
\right].
\]
Thus \(V\) is separable across coordinates.

Fix \(g\) and \(s\), and define
\[
A_s(\beta):=
\log \mathbb E_{X\sim p^{\mathrm{pre}}(\cdot\mid s)}e^{\beta r(X,s)}.
\]
As a log-moment-generating function, \(A_s\) is convex in \(\beta\). Therefore \(u\mapsto A_s(u/(\alpha w_g^0))\) is convex, and so is its expectation over \(S\sim\mu_g\). Multiplication by the positive scalar \(\alpha w_g^0\) preserves convexity, hence each \(\phi_g\) is convex. Therefore \(V=\sum_{g=1}^G\phi_g\) is convex on \(\Delta_G\).

For strict convexity in coordinate \(w_g\), note that
\[
A_s''(\beta)=\mathrm{Var}_{X\sim \pi_{\beta,s}}[r(X,s)],
\]
where
\[
\pi_{\beta,s}(x)
\propto
p^{\mathrm{pre}}(x\mid s)e^{\beta r(x,s)}.
\]
If \(r(X,s)\) is not almost surely constant under \(p^{\mathrm{pre}}(\cdot\mid s)\), then \(A_s\) is strictly convex. Therefore, if the set of such prompts in group \(g\) has positive \(\mu\)-measure, then \(\phi_g\) is strictly convex, and hence \(V\) is strictly convex in \(w_g\).

We next compute the gradient. Since \(r\) is bounded, differentiation under the expectation is justified by dominated convergence. For each \(g\in[G]\),
\[
\frac{\partial V(w)}{\partial w_g}
=
\alpha w_g^0\,
\mathbb E_{S\sim\mu_g}\!\left[
\frac{\partial}{\partial w_g}
\log
\mathbb E_{X\sim p^{\mathrm{pre}}(\cdot\mid S)}
\exp\!\left(\frac{w_g}{\alpha w_g^0}r(X,S)\right)
\right].
\]
Differentiating the logarithm gives
\[
\frac{\partial V(w)}{\partial w_g}
=
\alpha w_g^0\,
\mathbb E_{S\sim\mu_g}\!\left[
\frac{
\mathbb E_{X\sim p^{\mathrm{pre}}(\cdot\mid S)}
\left[
\exp\!\left(\frac{w_g}{\alpha w_g^0}r(X,S)\right)\frac{r(X,S)}{\alpha w_g^0}
\right]
}{
\mathbb E_{X\sim p^{\mathrm{pre}}(\cdot\mid S)}
\exp\!\left(\frac{w_g}{\alpha w_g^0}r(X,S)\right)
}
\right].
\]
The factor \(\alpha w_g^0\) cancels, so
\[
\frac{\partial V(w)}{\partial w_g}
=
\mathbb E_{S\sim\mu_g}\!\left[
\frac{
\mathbb E_{X\sim p^{\mathrm{pre}}(\cdot\mid S)}
\left[
r(X,S)\exp\!\left(\frac{w_g}{\alpha w_g^0}r(X,S)\right)
\right]
}{
\mathbb E_{X\sim p^{\mathrm{pre}}(\cdot\mid S)}
\exp\!\left(\frac{w_g}{\alpha w_g^0}r(X,S)\right)
}
\right].
\]
For \(S\sim\mu_g\), one has \(\rho_w(S)=w_g/w_g^0\), hence the ratio above is precisely
\[
\mathbb E_{X\sim p_w^*(\cdot\mid S)}[r(X,S)].
\]
Therefore
\[
\frac{\partial V(w)}{\partial w_g}
=
\mathbb E_{S\sim\mu_g}\mathbb E_{X\sim p_w^*(\cdot\mid S)}[r(X,S)]
=
R_g(p_w^*).
\]
The proof is complete.

\subsection{Proof of Proposition~\ref{prop:convergence:stage1}}

We first quantify the finite-sample bias of the self-normalized importance-sampling estimator used in Stage~1, and then combine this bound with the standard analysis of entropic mirror descent.

Let $w^\star \in \arg\min_{w\in \mathcal{W}_{KL}(\epsilon)} V(w)$
and assume throughout that $|r(x,s)|\leq \bar r$.
At iteration $t$, the $g$-th gradient coordinate is
\[
    \frac{\partial V(w^{(t)})}{\partial w_g}
    =
    \mathbb E_{S\sim\mu_g}
    \left[
        J(S;w^{(t)})
    \right],
\]
where, for a prompt $s$ belonging to group $g$,
\[
    J(s;w)
    =
    \frac{
        \mathbb E_{X\sim p^{\mathrm{pre}}(\cdot\mid s)}
        \left[
            r(X,s)
            \exp\!\left(
                \frac{w_g}{\alpha w_g^0}r(X,s)
            \right)
        \right]
    }{
        \mathbb E_{X\sim p^{\mathrm{pre}}(\cdot\mid s)}
        \left[
            \exp\!\left(
                \frac{w_g}{\alpha w_g^0}r(X,s)
            \right)
        \right]
    }.
\]

For each prompt $s$, Stage~1 approximates this quantity with
$M$ samples
\[
    X_1,\ldots,X_M
    \overset{\mathrm{i.i.d.}}{\sim}
    p^{\mathrm{pre}}(\cdot\mid s).
\]
Define
\[
    R_i := r(X_i,s),
    \qquad
    A_i :=
    \exp\!\left(
        \frac{w_g}{\alpha w_g^0}R_i
    \right).
\]
The estimator is
\[
    \widehat J_M(s;w)
    :=
    \frac{\sum_{i=1}^M A_iR_i}
         {\sum_{i=1}^M A_i}.
\]

\paragraph{Finite-sample bias of the estimator.}

Fix $s$, $g$, and $w$. Let
\[
    \lambda_g(w):=\frac{w_g}{\alpha w_g^0},
    \qquad
    \mu_A:=\mathbb E[A_i],
    \qquad
    \mu_{AR}:=\mathbb E[A_iR_i],
\]
so that
\[
    J(s;w)=\frac{\mu_{AR}}{\mu_A}.
\]
Also define
\[
    \overline A:=\frac1M\sum_{i=1}^M A_i,
    \qquad
    \overline{AR}:=\frac1M\sum_{i=1}^M A_iR_i.
\]
Then
\[
    \widehat J_M(s;w)-J(s;w)
    =
    \frac{
        \overline{AR}-J(s;w)\overline A
    }{\overline A}.
\]
Since
\[
    \mathbb E[
        \overline{AR}-J(s;w)\overline A
    ]=0,
\]
we obtain
\begin{align}
    \mathbb E[
        \widehat J_M(s;w)-J(s;w)
    ]
    &=
    \mathbb E\left[
        \left(
            \overline{AR}
            -
            J(s;w)\overline A
        \right)
        \left(
            \frac1{\overline A}
            -
            \frac1{\mu_A}
        \right)
    \right].
    \label{eq:snis-bias-decomp}
\end{align}

Because $0\leq w_g\leq1$ and $|R_i|\leq\bar r$, define
\[
    \kappa_g
    :=
    \frac{\bar r}{\alpha w_g^0}.
\]
Then
\[
    e^{-\kappa_g}
    \leq A_i
    \leq e^{\kappa_g}.
\]
In particular,
\[
    \overline A\geq e^{-\kappa_g},
    \qquad
    \mu_A\geq e^{-\kappa_g}.
\]
Applying Cauchy--Schwarz to \eqref{eq:snis-bias-decomp}, we have
\begin{align}
    \left|
        \mathbb E[
            \widehat J_M(s;w)-J(s;w)
        ]
    \right|
    &\leq
    \frac{1}{e^{-2\kappa_g}}
    \sqrt{
        \mathbb E[
            (\overline A-\mu_A)^2
        ]
        \,
        \mathbb E\left[
            \left(
                \overline{AR}
                -
                J(s;w)\overline A
            \right)^2
        \right]
    }.
    \label{eq:snis-cs}
\end{align}

Since the samples are i.i.d.,
\[
    \mathbb E[
        (\overline A-\mu_A)^2
    ]
    =
    \frac{\operatorname{Var}(A_i)}{M}.
\]
Moreover, because $-\bar r\leq J(s;w)\leq\bar r$, we have
\[
    |A_i(R_i-J(s;w))|
    \leq
    2\bar r e^{\kappa_g}.
\]
Therefore,
\[
    \operatorname{Var}
    \left(
        A_i(R_i-J(s;w))
    \right)
    \leq
    4\bar r^2e^{2\kappa_g}.
\]
Using also the bounded-variable inequality
\[
    \operatorname{Var}(A_i)
    \leq
    \frac14
    \left(
        e^{\kappa_g}-e^{-\kappa_g}
    \right)^2,
\]
we obtain from \eqref{eq:snis-cs}
\begin{align}
    \left|
        \mathbb E[
            \widehat J_M(s;w)-J(s;w)
        ]
    \right|
    &\leq
    \frac{\bar r}{M}
    \left(
        e^{4\kappa_g}
        -
        e^{2\kappa_g}
    \right).
    \label{eq:snis-bias}
\end{align}

Hence, defining
\[
    C_{\mathrm{IS}}
    :=
    \max_{g\in[G]}
    \bar r
    \left(
        e^{4\kappa_g}
        -
        e^{2\kappa_g}
    \right),
\]
the bias of every gradient coordinate satisfies
\[
    \left|
        \mathbb E[
            \widehat g_g^{(t)}
            \mid w^{(t)}
        ]
        -
        \frac{\partial V(w^{(t)})}{\partial w_g}
    \right|
    \leq
    \frac{C_{\mathrm{IS}}}{M}.
\]
Consequently, if
\[
    b^{(t)}
    :=
    \mathbb E[
        \widehat g^{(t)}
        \mid w^{(t)}
    ]
    -
    \nabla V(w^{(t)}),
\]
then
\begin{align}
    \|b^{(t)}\|_\infty
    \leq
    \frac{C_{\mathrm{IS}}}{M}.
    \label{eq:gradient-bias}
\end{align}

\paragraph{Mirror-descent convergence.}

Let
\[
    \xi^{(t)}
    :=
    \widehat g^{(t)}
    -
    \mathbb E[
        \widehat g^{(t)}
        \mid w^{(t)}
    ].
\]
Then
\[
    \mathbb E[
        \xi^{(t)}
        \mid w^{(t)}
    ]=0
\]
and
\[
    \nabla V(w^{(t)})
    =
    \widehat g^{(t)}
    -
    b^{(t)}
    -
    \xi^{(t)}.
\]

By convexity of $V$,
\[
    V(w^{(t)})-V(w^\star)
    \leq
    \left\langle
        \nabla V(w^{(t)}),
        w^{(t)}-w^\star
    \right\rangle.
\]
Taking conditional expectation and using the martingale-difference
property of $\xi^{(t)}$ gives
\begin{align}
    \mathbb E\left[
        V(w^{(t)})-V(w^\star)
        \mid w^{(t)}
    \right]
    &\leq
    \mathbb E\left[
        \left\langle
            \widehat g^{(t)},
            w^{(t)}-w^\star
        \right\rangle
        \,\middle|\,
        w^{(t)}
    \right]
    -
    \left\langle
        b^{(t)},
        w^{(t)}-w^\star
    \right\rangle .
\end{align}
Since $w^{(t)},w^\star\in\Delta_G$,
\[
    \|w^{(t)}-w^\star\|_1\leq2,
\]
and therefore, by \eqref{eq:gradient-bias},
\begin{align}
    -
    \left\langle
        b^{(t)},
        w^{(t)}-w^\star
    \right\rangle
    \leq
    \frac{2C_{\mathrm{IS}}}{M}.
    \label{eq:bias-inner-product}
\end{align}

For entropic mirror descent with KL divergence, the standard
one-step inequality gives
\begin{align}
    \left\langle
        \widehat g^{(t)},
        w^{(t)}-w^\star
    \right\rangle
    \leq
    \frac{
        D_{\mathrm{KL}}
        (w^\star\|w^{(t)})
        -
        D_{\mathrm{KL}}
        (w^\star\|w^{(t+1)})
    }{\eta}
    +
    \frac{\eta}{2}
    \|\widehat g^{(t)}\|_\infty^2.
    \label{eq:md-one-step}
\end{align}
Each $\widehat g_g^{(t)}$ is an average of SNIS estimates,
and every SNIS estimate is a convex combination of rewards.
Hence
\[
    |\widehat g_g^{(t)}|
    \leq\bar r,
    \qquad
    \|\widehat g^{(t)}\|_\infty
    \leq\bar r.
\]
Combining \eqref{eq:bias-inner-product} and
\eqref{eq:md-one-step}, and taking total expectation, yields
\begin{align}
    \mathbb E[
        V(w^{(t)})-V(w^\star)
    ]
    &\leq
    \frac1\eta
    \mathbb E\left[
        D_{\mathrm{KL}}
        (w^\star\|w^{(t)})
        -
        D_{\mathrm{KL}}
        (w^\star\|w^{(t+1)})
    \right]
    +
    \frac{\eta\bar r^2}{2}
    +
    \frac{2C_{\mathrm{IS}}}{M}.
\end{align}

Summing over $t=1,\ldots,T$ gives
\begin{align}
    \sum_{t=1}^T
    \mathbb E[
        V(w^{(t)})-V(w^\star)
    ]
    &\leq
    \frac{
        D_{\mathrm{KL}}
        (w^\star\|w^{(1)})
    }{\eta}
    +
    \frac{T\eta\bar r^2}{2}
    +
    \frac{2TC_{\mathrm{IS}}}{M}.
\end{align}

Define the averaged iterate
\[
    \widehat w_T
    :=
    \frac1T
    \sum_{t=1}^T w^{(t)}.
\]
By convexity of $V$ and Jensen's inequality,
\begin{align}
    \mathbb E[V(\widehat w_T)]
    -
    V(w^\star)
    \leq
    \frac{
        D_{\mathrm{KL}}
        (w^\star\|w^{(1)})
    }{\eta T}
    +
    \frac{\eta\bar r^2}{2}
    +
    \frac{2C_{\mathrm{IS}}}{M}.
    \label{eq:stage1-general-bound}
\end{align}

More generally, suppose
\[
    D_{\mathrm{KL}}
    (w^\star\|w^{(1)})
    \leq D.
\]
Choosing $\eta=\sqrt{\frac{2D}{\bar r^2T}}$
in \eqref{eq:stage1-general-bound} gives
\[
    \mathbb E[V(\widehat w_T)]
    -
    V(w^\star)
    \leq
    \bar r
    \sqrt{
        \frac{2D}{T}
    }
    +
    \frac{2C_{\mathrm{IS}}}{M}.
\]
Therefore,
\[
    \mathbb E[V(\widehat w_T)]
    -
    \min_{w\in\mathcal W}V(w)
    =
    O\!\left(
        \frac1{\sqrt T}
        +
        \frac1M
    \right).
\]

For $\mathcal W=\Delta_G$, choosing a uniform initialization gives
$D\leq\log G$. For
$\mathcal W=\mathcal W_{\mathrm{KL}}(\epsilon)$, choosing
$w^{(1)}=w^0$ gives the sharper bound $D\leq\epsilon$.
This completes the proof.

\subsection{Proof of Proposition\ref{prop:sensitivity}}
We first derive a pointwise bound for each prompt $s$, and then average over $s$.

Fix an arbitrary prompt $s$, and let $g:=G(s)$ be its group index. Define
$
\beta:=\frac{\hat w_g}{\alpha w_g^0},
\qquad
\beta^*:=\frac{w_g^*}{\alpha w_g^0}.
$
Also define the log-partition function
$
A_s(t):=
\log \mathbb E_{X\sim p^{\mathrm{pre}}(\cdot\mid s)}
\big[e^{t\,r(X,s)}\big].
$
By definition of $\hat p$ and $p^*$, we have
$
\hat p(x\mid s)
=
p^{\mathrm{pre}}(x\mid s)\exp\!\big(\beta r(x,s)-A_s(\beta)\big),
$
and
$
p^*(x\mid s)
=
p^{\mathrm{pre}}(x\mid s)\exp\!\big(\beta^* r(x,s)-A_s(\beta^*)\big).
$

We now compute the conditional KL divergence between these two tilted distributions. By definition,
\begin{align*}
\mathrm{KL}\!\big(\hat p(\cdot\mid s)\,\|\,p^*(\cdot\mid s)\big)
&=
\mathbb E_{X\sim \hat p(\cdot\mid s)}
\left[
\log \frac{\hat p(X\mid s)}{p^*(X\mid s)}
\right].
\end{align*}
Using the expressions above,
\begin{align*}
\log \frac{\hat p(x\mid s)}{p^*(x\mid s)}
&=
\beta r(x,s)-A_s(\beta)-\beta^* r(x,s)+A_s(\beta^*) \\
&=
(\beta-\beta^*)r(x,s)-A_s(\beta)+A_s(\beta^*).
\end{align*}
Therefore,
\begin{align*}
\mathrm{KL}\!\big(\hat p(\cdot\mid s)\,\|\,p^*(\cdot\mid s)\big)
&=
(\beta-\beta^*)\,
\mathbb E_{X\sim \hat p(\cdot\mid s)}[r(X,s)]
-A_s(\beta)+A_s(\beta^*).
\end{align*}

Next, we identify the derivative of $A_s$. By differentiation under the expectation,
\begin{align*}
A_s'(t)
&=
\frac{
\mathbb E_{X\sim p^{\mathrm{pre}}(\cdot\mid s)}
\big[r(X,s)e^{t r(X,s)}\big]
}{
\mathbb E_{X\sim p^{\mathrm{pre}}(\cdot\mid s)}
\big[e^{t r(X,s)}\big]
}.
\end{align*}
But this is exactly the expectation of $r(X,s)$ under the tilted distribution with parameter $t$. In particular, at $t=\beta$,
$
A_s'(\beta)=\mathbb E_{X\sim \hat p(\cdot\mid s)}[r(X,s)].
$
Hence
\begin{align*}
\mathrm{KL}\!\big(\hat p(\cdot\mid s)\,\|\,p^*(\cdot\mid s)\big)
&=
(\beta-\beta^*)A_s'(\beta)-A_s(\beta)+A_s(\beta^*) \\
&=
A_s(\beta^*)-A_s(\beta)-A_s'(\beta)(\beta^*-\beta).
\end{align*}
Thus the KL divergence is precisely the Bregman divergence of the convex function $A_s$ evaluated at $(\beta^*,\beta)$.

We now upper bound this Bregman divergence. Differentiating once more,
\begin{align*}
A_s''(t)
&=
\frac{
\mathbb E[r(X,s)^2 e^{t r(X,s)}]
}{
\mathbb E[e^{t r(X,s)}]
}
-
\left(
\frac{
\mathbb E[r(X,s)e^{t r(X,s)}]
}{
\mathbb E[e^{t r(X,s)}]
}
\right)^2.
\end{align*}
This is the variance of $r(X,s)$ under the tilted distribution with parameter $t$, namely
$
A_s''(t)=\mathrm{Var}_{X\sim p_{t,s}}[r(X,s)],
$
where
$
p_{t,s}(x)\propto p^{\mathrm{pre}}(x\mid s)e^{t r(x,s)}.
$
Since $|r(x,s)| \leq \overline{r} $, we have
$
\mathrm{Var}_{X\sim p_{t,s}}[r(X,s)]
\le
\mathbb E_{X\sim p_{t,s}}[r(X,s)^2]
\le
\overline{r}^2.
$
Hence
$
A_s''(t)\le \overline{r}^2
\qquad\text{for all }t.
$

Since $A_s$ is twice differentiable and $A_s''(t)\le \overline{r}^2$, Taylor's theorem with remainder gives
\begin{align*}
A_s(\beta^*)
&=
A_s(\beta)+A_s'(\beta)(\beta^*-\beta)+\frac12 A_s''(\xi_s)(\beta^*-\beta)^2
\end{align*}
for some $\xi_s$ between $\beta$ and $\beta^*$. Therefore,
\begin{align*}
A_s(\beta^*)-A_s(\beta)-A_s'(\beta)(\beta^*-\beta)
&=
\frac12 A_s''(\xi_s)(\beta^*-\beta)^2 \\
&\le
\frac{\overline{r}^2}{2}(\beta^*-\beta)^2.
\end{align*}
Combining this with the expression for the conditional KL divergence yields
\begin{align*}
\mathrm{KL}\!\big(\hat p(\cdot\mid s)\,\|\,p^*(\cdot\mid s)\big)
&\le
\frac{\overline{r}^2}{2}(\beta^*-\beta)^2.
\end{align*}
Substituting the definitions of $\beta$ and $\beta^*$, we obtain
\begin{align*}
\mathrm{KL}\!\big(\hat p(\cdot\mid s)\,\|\,p^*(\cdot\mid s)\big)
&\le
\frac{\overline{r}^2}{2}
\left(
\frac{\hat w_g-w_g^*}{\alpha w_g^0}
\right)^2 \\
&=
\frac{\overline{r}^2}{2\alpha^2}
\frac{(\hat w_g-w_g^*)^2}{(w_g^0)^2}.
\end{align*}

We now average over prompts. By definition,
\begin{align*}
\mathrm{KL}_{\mu}(\hat p\|p^*)
&:=
\mathbb E_{S\sim\mu}
\Big[
\mathrm{KL}\!\big(\hat p(\cdot\mid S)\,\|\,p^*(\cdot\mid S)\big)
\Big].
\end{align*}
Using the decomposition $\mu(s)=\sum_{g=1}^G w_g^0 \mu_g(s)$, we may write
\begin{align*}
\mathrm{KL}_{\mu}(\hat p\|p^*)
&=
\sum_{g=1}^G
w_g^0\,
\mathbb E_{S\sim \mu_g}
\Big[
\mathrm{KL}\!\big(\hat p(\cdot\mid S)\,\|\,p^*(\cdot\mid S)\big)
\Big].
\end{align*}
For $S\sim\mu_g$, the prompt belongs to group $g$, so the previous pointwise bound applies:
\begin{align*}
\mathrm{KL}\!\big(\hat p(\cdot\mid S)\,\|\,p^*(\cdot\mid S)\big)
\le
\frac{\overline{r}^2}{2\alpha^2}
\frac{(\hat w_g-w_g^*)^2}{(w_g^0)^2}.
\end{align*}
Hence
\begin{align*}
\mathrm{KL}_{\mu}(\hat p\|p^*)
&\le
\sum_{g=1}^G
w_g^0\cdot
\frac{\overline{r}^2}{2\alpha^2}
\frac{(\hat w_g-w_g^*)^2}{(w_g^0)^2} \\
&=
\frac{\overline{r}^2}{2\alpha^2}
\sum_{g=1}^G
\frac{(\hat w_g-w_g^*)^2}{w_g^0}.
\end{align*}
This completes the proof.

\subsection{Proof of Proposition~\ref{prop:robust}}
By definition,
$
V^*
=
\max_p \min_{w\in \mathcal W_{\mathrm{KL}}(\epsilon)} L(p,w).
$
Since $p^*$ is a maximizer, we have
$$
V^*
=
\min_{w\in \mathcal W_{\mathrm{KL}}(\epsilon)} L(p^*,w).
$$
For any $w^{\mathrm{te}}\in \mathcal W_{\mathrm{KL}}(\epsilon)$, we have
$$
\min_{w\in \mathcal W_{\mathrm{KL}}(\epsilon)} L(p^*,w)
\le
L(p^*,w^{\mathrm{te}}).
$$
Substituting the definition of $L$ gives
$$
J(p^*;w^{\mathrm{te}})-\alpha\,\mathrm{KL}_{\mu}(p^*\|p^{\mathrm{pre}})
\ge
V^*.
$$
This proves the claim.

\newpage
\section{Detailed Algorithm}
To ensure completeness, below we provide a detailed pseudocode for our \AlgNameShort based on the fine-tuning solver of adjoint matching \citep{domingo2024adjoint}. When applying \AlgNameShort to discrete diffusion models, one can readily substitute this solver with a suitable alternative.

\begin{algorithm}[H]
\caption{Group Distributionally Robust Generative Optimization}
\label{alg:gdrgo}
\resizebox{0.92\textwidth}{!}{
  \begin{minipage}{\textwidth}
\begin{algorithmic}[1]
\REQUIRE Pretrained model $p^{\mathrm{pre}}$, reward oracle $r(x,s)$, group map $G(\cdot)$, regularization parameter $\alpha$, feasible set $W \in \{\Delta_G,\mathcal W_{\mathrm{KL}}(\epsilon)\}$, step sizes $\{\eta_t\}_{t=0}^{T-1}$, number of iterations $T$, inner sample size $m$
\STATE \textbf{\textit{// Stage 1: Optimal Weight Optimization}}
\STATE Initialize $w^{(0)} \in W$
\FOR{$t=0,1,\dots,T-1$}
    \FOR{each group $g \in [G]$}
        \STATE Sample a minibatch of prompts $S_g^{(t)} \sim \mu_g$
        \FOR{each prompt $s \in S_g^{(t)}$}
            \STATE Draw $x_1,\dots,x_m \sim p^{\mathrm{pre}}(\cdot\mid s)$, and compute $a_i = \exp\!\left(\frac{w_g^{(t)}}{\alpha w_g^0}\,r(x_i,s)\right)$, $i=1,\dots,m$
            \STATE Normalize $\omega_i=\frac{a_i}{\sum_{j=1}^m a_j}$ for $i=1,\dots,m$
            \STATE Form the prompt-level estimator $\widehat J(s;w^{(t)}) = \sum_{i=1}^m \omega_i\,r(x_i,s)$
        \ENDFOR
        \STATE Set the $g$-th stochastic gradient coordinate
        $
        \widehat g_g^{(t)}
        =
        \frac{1}{|S_g^{(t)}|}
        \sum_{s\in S_g^{(t)}} \widehat J(s;w^{(t)})
        $
    \ENDFOR
    \STATE Form the multiplicative-weights update
    $
    \widetilde w_g
    =
    w_g^{(t)}\exp(-\eta_t \widehat g_g^{(t)}),
    \quad g\in[G]
    $
    \STATE Normalize
    $
    \bar w_g
    =
    \frac{\widetilde w_g}{\sum_{h=1}^G \widetilde w_h},
    \quad g\in[G]
    $
    \IF{$W=\Delta_G$}
        \STATE Set $w^{(t+1)} \gets \bar w$
    \ELSE
        \STATE Set
        $
        w^{(t+1)}
        \gets
        \Pi_{\mathcal W_{\mathrm{KL}}(\epsilon)}^{\mathrm{KL}}(\bar w)
        :=
        \arg\min_{w\in \mathcal W_{\mathrm{KL}}(\epsilon)}
        \mathrm{KL}(w\|\bar w)
        $
    \ENDIF
\ENDFOR
\STATE Output the averaged weight vector $\widehat w = \frac{1}{T}\sum_{t=1}^T w^{(t)}$
\STATE \textbf{\textit{// Stage 2: Single Fine-Tuning Step}}
\STATE Define the scaling $\rho_{\widehat w}(s) = \frac{\widehat w_{G(s)}}{w_{G(s)}^0}$, and the pseudo-reward $\widetilde r_{\widehat w}(x,s) = \rho_{\widehat w}(s)\,r(x,s)$
\STATE Initialize fine-tuned vector fields: $u^{\text{finetune}_{\theta}} = u^{\text{pre}}$ with parameters $\theta$.
\FOR{$n \in \{0, \dots, N-1\}$}
    \STATE Sample $m$ trajectories $\boldsymbol{X} = (X_t)_{t \in \{0, \dots, 1\}}$ with memoryless noise schedule $\sigma(t)$, \textit{e.g.}:
    $$X_{t+h} = X_t + h \left( 2 u_\theta^{\text{finetune}}(X_t, t) - \frac{\dot{\alpha}_t}{\alpha_t} X_t \right) + \sqrt{h} \sigma(t) \varepsilon_t, \quad \varepsilon_t \sim \mathcal{N}(0, I), \quad X_0 \sim \mathcal{N}(0, I). $$
    \STATE For each trajectory, solve the \textit{lean adjoint ODE} backwards in time from $t=1$ to $0$, \textit{e.g.}:
    $$\tilde{a}_{t-h} = \tilde{a}_t + h \tilde{a}_t^\top \nabla_{X_t} \left( 2 u^{\text{pre}}(X_t, t) - \frac{\dot{\alpha}_t}{\alpha_t} X_t \right), \quad \tilde{a}_1 = -\nabla_{X_1} \widetilde r_{\widehat w}^*(X_1). 
    $$
    \STATE Note that $X_t$ and $\tilde{a}_t$ should be computed without gradients, \textit{i.e.}, $X_t = \texttt{stopgrad}(X_t)$, $\tilde{a}_t = \texttt{stopgrad}(\tilde{a}_t)$.
    
    \STATE For each trajectory, compute the Adjoint Matching objective:
        $$\mathcal{L}(\theta) = \sum_{t \in \{0, \dots, 1-h\}} \left\| \frac{2}{\sigma(t)} (u_\theta^{\text{finetune}}(X_t, t) - u^{\text{pre}}(X_t, t)) + \sigma(t) \tilde{a}_t \right\|^2.$$
    \STATE Compute the gradient $\nabla_\theta \mathcal{L}(\theta)$ and update $\theta$ using favorite gradient descent algorithm.
\ENDFOR
\STATE \textbf{Output:} Final robust model $p_\theta$ and estimated optimal mixture weights $\widehat w$
\end{algorithmic}
\end{minipage}
}
\end{algorithm}

\newpage
\section{Experimental Details}
\label{app:experimental_details}

\subsection{2D Example}

\subsubsection{Closed-Form Derivations for the 2D Gaussian Example}
\label{app:2d_gaussian}

This section provides the explicit mathematical derivations for the 2D toy problem presented in Section~\ref{sec:exp-2d}.

\paragraph{Optimal Target Distributions.}
For any group-dependent scaling vector $\rho \in \mathbb{R}_+^2$, the KL-regularized objective with pseudo-reward $\rho_g r(x,g)$ yields an exponential-tilt optimizer:
$$p_\rho^*(x|g) \propto p^{pre}(x|g)\exp\left(\frac{\rho_g}{\alpha}a^\top x\right).$$

Given that the pretrained model is a group-conditional Gaussian, $p^{pre}(\cdot|g) = \mathcal{N}(\mu_g, \Sigma_g)$, and the exponent is linear in $x$, the tilted distribution remains Gaussian with an unchanged covariance and a shifted mean:
$$p_\rho^*(\cdot|g) = \mathcal{N}\left(\mu_g + \frac{\rho_g}{\alpha}\Sigma_g a, \Sigma_g\right).$$

Consequently, the reward distribution $r(X, g) = a^\top X$ for group $g$ under this tilted policy follows a one-dimensional Gaussian:
$$r(X, g) \sim \mathcal{N}\left(a^\top \mu_g + \frac{\rho_g}{\alpha}a^\top \Sigma_g a, a^\top \Sigma_g a\right).$$

\paragraph{Dual Value Function for \AlgNameShort.}
To find the optimal robust weights $w^*$, we must minimize the dual value function $V(w)$. Let $c_g := a^\top \mu_g$ represent the baseline expected reward, and let $q_g := a^\top \Sigma_g a$ represent the reward variance for group $g$. Based on our derivation of the partition function for the Gaussian tilt, the log-partition value function reduces to a simple convex quadratic over the simplex:
$$V(w) = \sum_{g=1}^2 \left( w_g c_g + \frac{w_g^2}{2\alpha w_g^0} q_g \right), \quad w \in \Delta_2.$$

The optimal mixture $w^*$ is obtained analytically by substituting $w_2 = 1 - w_1$ and solving the first-order stationarity condition $\frac{d}{dw_1} V(w_1, 1-w_1) = 0$ (clipping to $[0,1]$ if needed to ensure projection onto the simplex). Once $w^*$ is found, the robust scaling vector is exactly $\rho^*_g = w^*_g / w^0_g$. Traditional fine-tuning, by comparison, bypasses this minimization entirely and implicitly assumes a uniform tilt $\rho = (1,1)$.

Table~\ref{tab:2d_toy_rewards} summarizes the group-wise expected rewards under the pretrained model, the traditional fine-tuning target, and the \AlgNameShort target. By relying solely on the pretrained model to identify the optimal mixture weights $w^*$, \AlgNameShort substantially improves the worst-case group performance and corrects disparities that are fundamentally invisible to standard fine-tuning.

\begin{table}[ht]
\centering
\caption{2D toy: closed-form group-wise expected rewards. Here $c_g=a^\top\mu_g$ and $q_g=a^\top\Sigma_ga$. In the implementation we report numerical values computed from the chosen $(\mu_g,\Sigma_g,a)$ and the optimizer $w^*$.}
\label{tab:2d_toy_rewards}
\resizebox{\textwidth}{!}{
\begin{tabular}{lcccc}
\toprule
Method & $\mathbb{E}[r|1]$ & $\mathbb{E}[r|2]$ & $\min_{g}\mathbb{E}[r|g]$ & $|\mathbb{E}[r|1]-\mathbb{E}[r|2]|$ \\
\midrule
Pretrained $p^{pre}$ & $c_1$ & $c_2$ & $\min(c_1,c_2)$ & $|c_1-c_2|$  \\
Traditional FT ($\rho=(1,1)$) & $c_1+q_1/\alpha$ & $c_2+q_2/\alpha$ & $\min(c_1+q_1/\alpha, c_2+q_2/\alpha)$ & $|(c_1-c_2)+(q_1-q_2)/\alpha|$  \\
Group DRGO ($\rho^*$) & $c_1+\rho_1^*q_1/\alpha$ & $c_2+\rho_2^*q_2/\alpha$ & $\min(\cdot)$ & $|(c_1-c_2)+(\rho_1^*q_1 - \rho_2^*q_2)/\alpha|$  \\
\bottomrule
\end{tabular}
}
\end{table}

\subsubsection{Implementation}
\label{app:2d_impl}

\paragraph{Parameters.}
We use $w^0=(0.2,0.8)$, $\alpha=0.2$, $a=(1,1)/\sqrt{2}$, $\mu_1=(-2,-1.25)$, $\Sigma_1=0.36\,I_2$, $\mu_2=(1,0.4)$, and $\Sigma_2=R\,\mathrm{diag}(1.4,0.3)\,R^\top$ with $R$ the rotation by $35^\circ$, giving $c=(-2.30,\,0.99)$ and $q=(0.36,\,1.37)$. Substituting $w_2=1-w_1$ into $V$ gives
$$w_1^*=\mathrm{clip}\!\left(\frac{\alpha(c_2-c_1)+q_2/w^0_2}{q_1/w^0_1+q_2/w^0_2},\,0,\,1\right)=0.674,$$
hence $w^*=(0.674,0.326)$ and $\rho^*=w^*/w^0=(3.37,0.41)$. The rows of Table~\ref{tab:2d_toy_rewards} evaluate to $(\mathbb{E}[r|1],\mathbb{E}[r|2])=(-2.30,0.99)$, $(-0.50,7.82)$, and $(3.77,3.77)$, with gaps $3.29$, $8.32$, and $0$. Figure~\ref{fig:2d}(a--c) draws $4000$ samples split as $800/3200$ according to $w^0$; the densities in (d) are the analytic Gaussians. Because the optimal tilt moves Group~1 by about ten reward standard deviations, importance sampling from $p^{\mathrm{pre}}$ is uninformative in this regime, so Stage~1 uses the analytic minimizer of $V$.

\paragraph{AGDRO.} To implement AGDRO \citep{ramesh2024group},
we parameterize the generator as $p_\theta(\cdot\mid g)=\mathcal{N}(m_g,\Sigma_g)$ with trainable means $m_g$ and fixed covariances; this family contains $p^*_\rho$ for every $\rho$. The reference $p^{\mathrm{pre}}$ is frozen, $m$ is initialized at $\mu$, and $w$ at $w^0$. The objective is
$$\mathcal{L}(m,w)=\sum_g w_g\,a^\top m_g-\alpha\sum_g w^0_g\,\tfrac12(m_g-\mu_g)^\top\Sigma_g^{-1}(m_g-\mu_g).$$
Each round consists of (i) estimating the group rewards $\widehat{J}_g$ from the current generator, either exactly as $a^\top m_g$ or from $128$ fresh samples of $\mathcal{N}(m_g,\Sigma_g)$ per group ($B=8$ contexts, $M=16$ outputs; ``stochastic probes'' in Figure~\ref{fig:2d}); (ii) one entropic mirror-descent step $w_g\propto w_g\exp(-\eta_w\widehat{J}_g)$ with $\eta_w=0.1$, followed by the KL-ball projection when $\mathcal{W}=\mathcal{W}_{\mathrm{KL}}(\epsilon)$; and (iii) setting $\rho=w/w^0$ and taking $K$ gradient-ascent steps
$$m_g\leftarrow m_g+\eta\,f_g\big[\rho_g a-\alpha\Sigma_g^{-1}(m_g-\mu_g)\big],\qquad \eta=1,$$
where $f_g$ is the fraction of group-$g$ contexts in a batch of $64$ contexts drawn from the nominal mixture $\mu$ ($f_g=w^0_g$ in the exact variant). Only the reward is scaled by $\rho$, and the reference is never reset. We run $T=4000$ model steps and report the last iterate. For $K\in\{1,10,100\}$ with exact estimates, the final $w$ and $m$ agree with the closed form to numerical precision ($\|w-w^*\|_\infty\le10^{-8}$, $\mathrm{KL}_\mu(p_{\theta_T}\|p^*_{w^*})\le10^{-15}$); with stochastic probes they fluctuate around it ($w_1=0.674\pm0.007$, $\mathrm{KL}_\mu\approx2\times10^{-5}$). The same holds for $\mathcal{W}_{\mathrm{KL}}(\epsilon)$ with $\epsilon\in\{0.02,0.1,0.3\}$ and $\epsilon=0$, which recovers traditional fine-tuning.

\subsubsection{Additional results}
\label{app:2d_additional}

\begin{figure}[ht]
    \centering
    \includegraphics[width=0.75\linewidth]{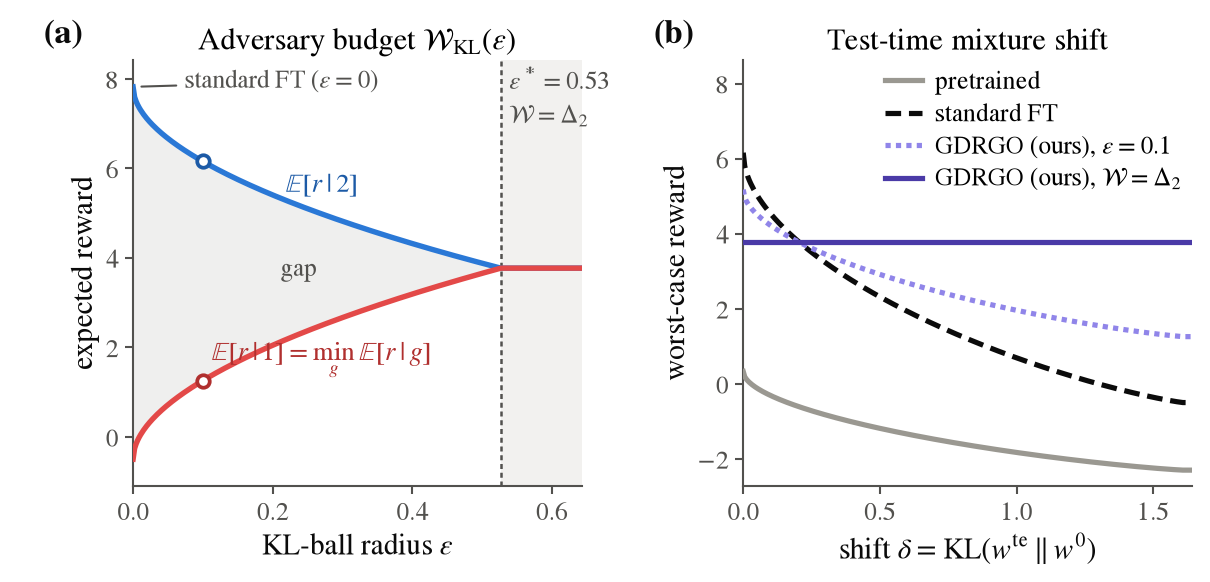}
    \caption{2D example with the KL-ball uncertainty set. \textbf{(a)}: Group-wise expected rewards of the \AlgNameShort target as a function of the radius $\epsilon$ of $\mathcal{W}_{\mathrm{KL}}(\epsilon)$; $\epsilon=0$ is traditional fine-tuning and the constraint is inactive for $\epsilon\ge\epsilon^*=\mathrm{KL}(w^*\|w^0)=0.53$. Circles mark $\epsilon=0.1$. \textbf{(b)}: Worst-case reward $\min_{w^{\mathrm{te}}:\,\mathrm{KL}(w^{\mathrm{te}}\|w^0)\le\delta}\sum_g w^{\mathrm{te}}_g\,\mathbb{E}[r\mid g]$ under a test-time group-mixture shift of size $\delta$.}
    \label{fig:2d_appendix}
\end{figure}

We provide some additional results in this section.
Figure~\ref{fig:2d_appendix}(a) shows how the radius $\epsilon$ interpolates between traditional fine-tuning and full robustness: as $\epsilon$ grows, the minority-group reward increases and the majority-group reward decreases monotonically until the two coincide at $\epsilon^*$. 

Figure~\ref{fig:2d_appendix}(b) evaluates each target under the worst group mixture within KL distance $\delta$ of $w^0$; with two groups this amounts to shifting mass toward the minority group. Traditional fine-tuning has the highest nominal reward but degrades rapidly as $\delta$ increases, i.e.\ when all test prompts come from Group~1. \AlgNameShort with $\mathcal{W}=\Delta_2$ is constant at $3.77$ for every shift, as guaranteed by Proposition~\ref{prop:robust}, and dominates traditional fine-tuning for $\delta\gtrsim0.2$. This illustrates the robustness of \AlgNameShort under test-time mixture shifts.

\subsection{Text-to-Image Generation}\label{app:detail:image}

\subsubsection{Task, Data, and Semantic Groups}

We fine-tune Stable Diffusion v1.5 \citep{rombach2022high} to increase ImageReward \citep{xu2023imagereward}, a learned human-preference score, which we use as the reward $r$ without normalization or clipping. Each prompt is assigned to one of seven semantic groups---\emph{Abstract}, \emph{Animal}, \emph{Food}, \emph{Human}, \emph{Architecture}, \emph{Landscape}, \emph{Vehicle}---by a keyword-based rule classifier (substring matching with a fixed priority order), applied identically at training and test time.  
Because the rarest group is underrepresented in the raw corpus, we augment the prompt pool with additional food prompts so that every group has adequate training coverage; the augmentation is identical for all methods.  The resulting training set contains 10{,}400 prompts with mixture $w^0 = (30.7\%, 11.7\%, 4.6\%, 37.0\%, 4.1\%, 7.9\%, 4.0\%)$ in the group order above: \emph{Human} and \emph{Abstract} dominate, while \emph{Food}, \emph{Architecture}, and \emph{Vehicle} each hold roughly $4\%$.  Evaluation uses a held-out benchmark of 100 prompts with group counts $(30, 11, 4, 23, 8, 11, 13)$.

\subsubsection{Post-training Setup}

All methods are trained with Adjoint Matching \citep{domingo2024adjoint} in a replay-buffer variant: the buffer holds 100 prompt trajectories, each optimizer step consumes a random subset of stored timesteps, and the buffer is regenerated from the current model every 8 optimizer steps (101 regenerations per run).  For group-weighted methods, the group factor $\rho_g = w_g / w^0_g$ multiplies the per-sample reward gradient when the buffer is built, while the KL term, the reference model, and the reward model remain unchanged; all methods therefore share the same solver, data, compute budget, and $\alpha = 0.01$.  Each configuration is trained with 3 seeds; a run takes roughly 14 hours on a single NVIDIA GH200 GPU.  Full hyperparameters are listed in Table~\ref{tab:t2i-hparams}.

\begin{table}[H]
\caption{Post-training hyperparameters for text-to-image generation.}
\label{tab:t2i-hparams}
\centering
\begin{tabular}{lc}
\toprule
Setting & Value \\
\midrule
Training epochs & 10 \\
Optimizer & AdamW \\
Learning rate & $3 \times 10^{-6}$ \\
$(\beta_1, \beta_2)$ & $(0.9, 0.95)$ \\
Micro-batch size & 5 \\
Gradient accumulation & 25 \\
KL coefficient ($\alpha$) & $10^{-2}$ \\
Denoising steps & 50 \\
Timesteps sampled per trajectory & 4 \\
Classifier-free guidance scale & 7.5 \\
Prompt dropout & 0.2 \\
Replay buffer size (prompts) & 100 \\
Buffer refresh interval (optimizer steps) & 8 \\
Precision & fp32 \\
\bottomrule
\end{tabular}
\end{table}

\AlgNameShort estimates its fixed group weights from $m = 32$ pretrained samples per prompt on a group-stratified subset of 50 training prompts per group.  We optimize over $\{w \in \Delta_G : D_{\mathrm{KL}}(w \| w^0) \le \epsilon\}$ by mirror descent (2{,}000 iterations) with a bisection-based KL-ball projection. After collecting samples from the pre-trained model, this optimization in stage 1 only takes a few seconds.

The baselines are implemented as follows.  Heuristic-freq sets $w_g \propto 1/n_g$ with $n_g$ the training count of group $g$ (normalized to sum to one; $D_{\mathrm{KL}}(w\|w^0) = 1.16$). Heuristic-tilt-$x$ sets $w_g \propto \exp(-c\,\hat{J}^{\mathrm{pre}}_g)$ for $c \in \{2, 5\}$, 
with group rewards estimated from the same pretrained caches ($D_{\mathrm{KL}} = 0.37$ and $0.51$).
AGDRO uses the same KL radii and projection as \AlgNameShort, updating the adversary weight once per buffer regeneration (every 8 generator steps) with step size $\eta_w = 0.5$; each update probes the current generator with 4 prompts per group and 2 images per prompt (56 generations).  TFFT \citep{wang2026efficient} reweights samples by $\mathbf{1}\{r < t^\star\}/P^{\mathrm{pre}}(r \leq t^\star)$ without group information, so its expected weight under the pretrained model is one and the budget is matched; we searched $t^\star \in \{0.65, 0.75, 0.85, 1.0\}$ and report $t^\star = 0.75$, which achieved the best overall reward, with $\hat{P}^{\mathrm{pre}}(r < 0.75) = 0.69$ estimated from 1{,}000 fresh pretrained samples.

\subsubsection{Evaluation}

For each method we evaluate the final checkpoint of each of the 3 training seeds on the 100-prompt benchmark, generating 8 images per prompt under 3 evaluation seeds; per-prompt noise seeds are shared across methods, so all models denoise from identical noise.  ImageReward is averaged over the images of each prompt, prompt scores are averaged within each group, the worst-group reward is the minimum of the seven group means, the group average weights the seven groups equally, and the overall average is the mean over the 100 prompts.  Reported standard deviations are computed over the $3 \times 3 = 9$ runs (3 training seeds, 3 evaluation seeds).

\subsubsection{Additional results}

\begin{figure}[H]
    \centering
    \includegraphics[width=1.0\linewidth]{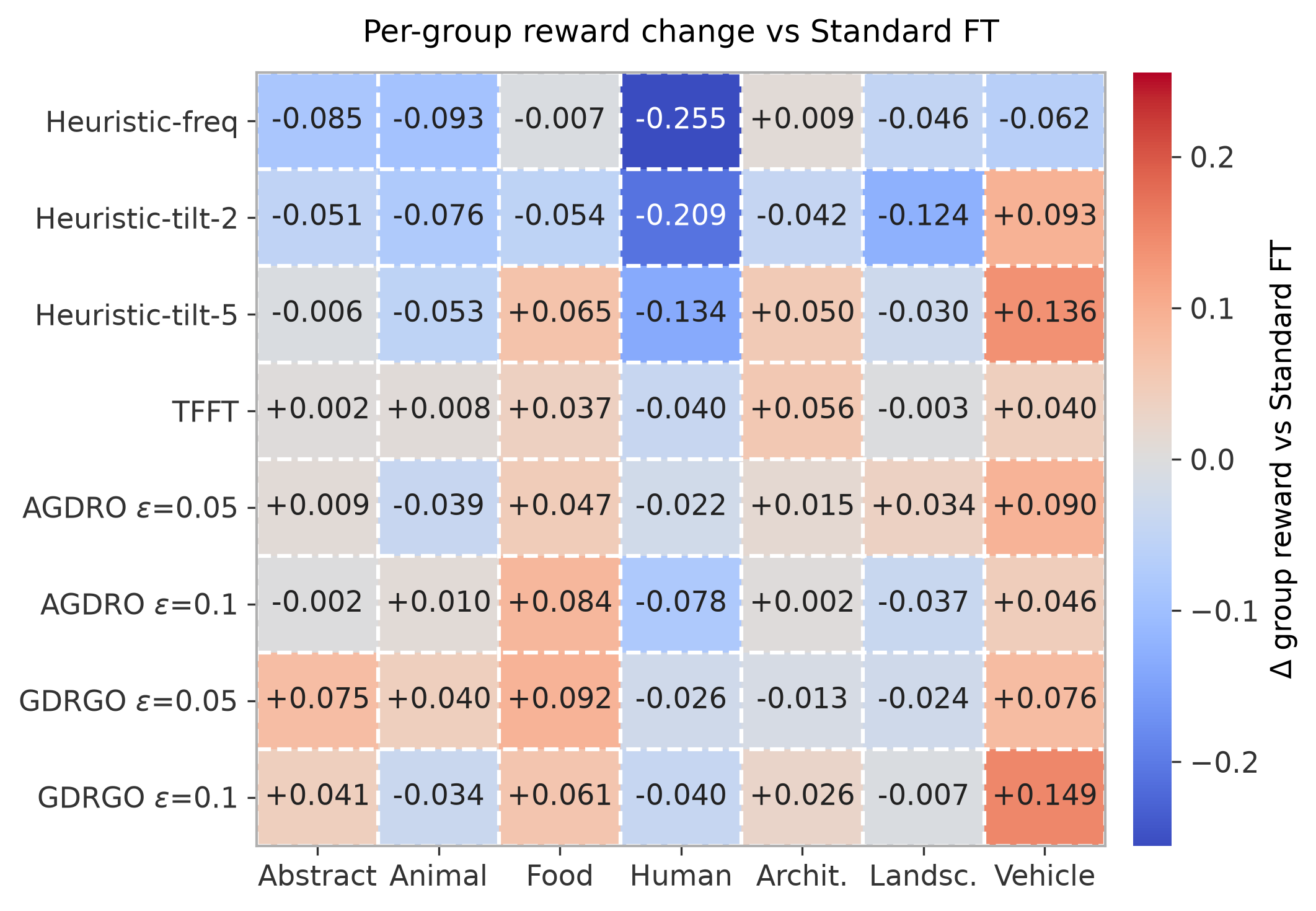}
    \caption{Per-group reward change relative to Standard FT.  Warm colors indicate improvement.} 
    \label{fig:f_heatmap}
\end{figure}

\paragraph{Group-wise gains and aggregate performance.} Figure~\ref{fig:f_heatmap} shows per-group reward changes relative to Standard FT.  \AlgNameShort  ($\epsilon = 0.05$) improves the up-weighted \emph{Abstract} group ($+0.08$) and the hardest group, \emph{Food} ($+0.10$), while leaving the down-weighted \emph{Human} group nearly unchanged ($-0.03$).  
Heuristic-freq and Heuristic-tilt-1 lose $0.27$ and $0.22$ on \emph{Human}, and also show performance degradation in other groups, which explains their poor aggregate performance in Table~\ref{tab:group_performance}.

\begin{figure}[H]
    \centering
    \includegraphics[width=0.8\linewidth]{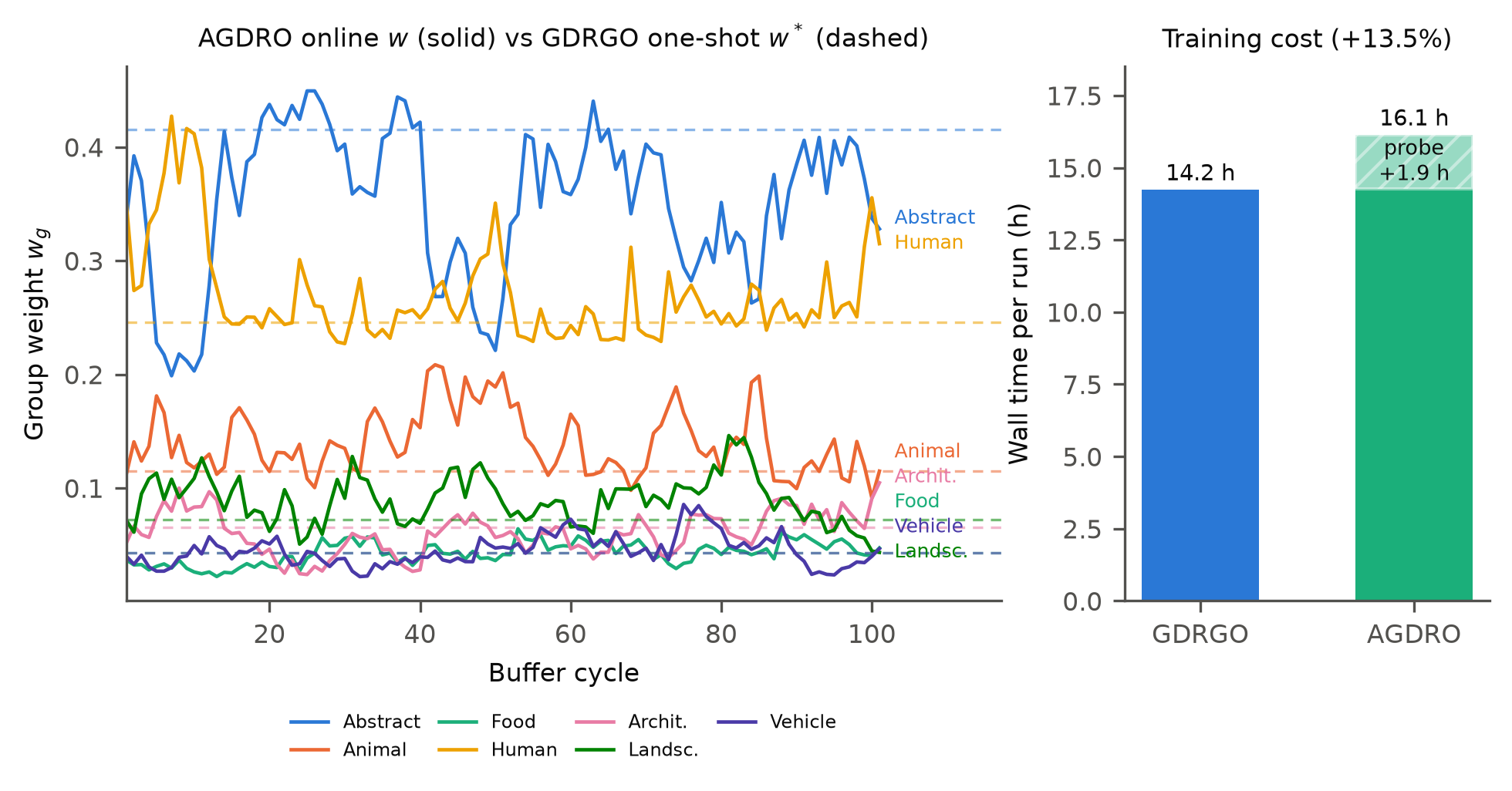}
    \caption{Comparison between GDRGO and AGDRO.  Left: AGDRO's online group weights (solid) oscillate around GDRGO's one-shot solution $w^*$ (dashed) throughout training.  Right: wall-clock per run; AGDRO's online probing adds $+1.9$h ($+13.5\%$).}
    \label{fig:t2i-agdro}
\end{figure}

\paragraph{Comparison with AGDRO.}
Figure~\ref{fig:t2i-agdro} tracks AGDRO's adversarial weights during training.  The online weights oscillate around the one-shot \AlgNameShort solution $w^*$ for the entire run without settling, because each update relies on a small-sample probe of the current generator.  \AlgNameShort reaches the same target with a single precomputation, whereas AGDRO's probing adds roughly $1.9$ hours of generation and scoring per run ($+13.5\%$ wall-clock), consistent with the 2D analysis in Section~\ref{sec:exp-2d}.

\begin{figure}[H]
    \centering
    \includegraphics[width=1.0\linewidth]{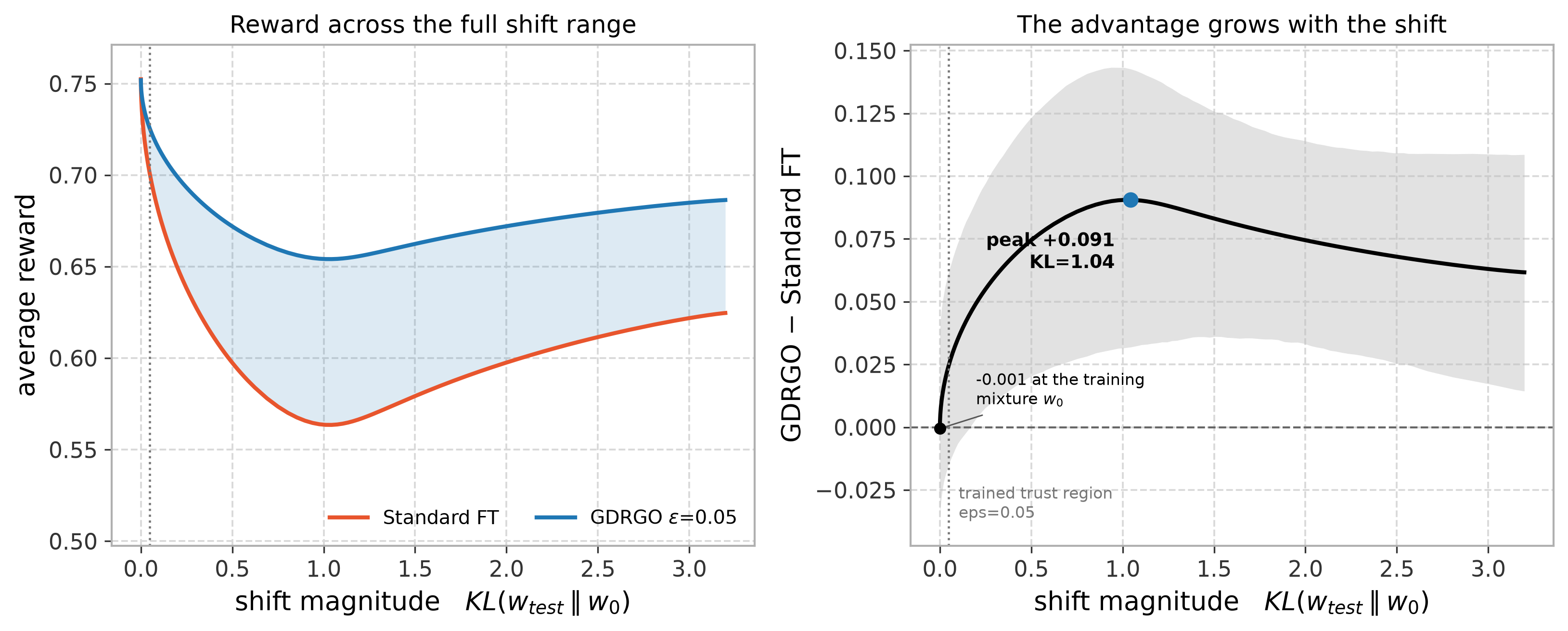}
    \caption{Reward under test-time mixture shifts $w_\beta \propto w^0\exp(-\beta J^{\mathrm{ref}})$.  Left: absolute rewards.  Right: \AlgNameShort minus Standard FT with a group-stratified paired-bootstrap band; the advantage is positive over the whole range and peaks at $+0.09$.}
    \label{fig:t2i-shift}
\end{figure}

\paragraph{Robustness under test-mixture shift.}
Figure~\ref{fig:t2i-shift} evaluates both \AlgNameShort and Standard FT under test-time group mixtures $w_\beta \propto w^0 \exp(-\beta J^{\mathrm{ref}})$, an exponential-tilt family that progressively shifts mass toward the groups that are hardest for the reference model; the tilt direction is a training-set quantity, not chosen from test outcomes.  To obtain denser per-group estimates we use an extended evaluation set that adds held-out \emph{Food} and \emph{Architecture} prompts (188 prompts in total).  \AlgNameShort ($\epsilon = 0.05$) dominates standard fine-tuning over the entire range $D_{\mathrm{KL}}(w_\beta \| w^0) \in [0, 3.2]$, with the advantage peaking at $+0.09$ around $D_{\mathrm{KL}} \approx 1$.


\paragraph{Ablations on $\epsilon$.}
To examine sensitivity to the robustness radius, we compare \AlgNameShort across $\epsilon \in [0.01, 1]$ with $\alpha = 10^{-2}$ fixed.  As shown in Table~\ref{tab:t2i-eps}, increasing the radius allows greater departure from the nominal group mixture: $D_{\mathrm{KL}}(w^* \| w^0)$ grows from $0.010$ at $\epsilon = 0.01$ to $0.837$ at $\epsilon = 1$.  The reported rewards vary non-monotonically in $\epsilon$.  The setting $\epsilon = 0.05$ achieves the best worst-group reward ($-0.008$), group average ($0.579$), and overall average ($0.672$), and $\epsilon = 0.1$ performs comparably.  A very small radius ($\epsilon = 0.01$) barely moves the group weights and stays close to standard fine-tuning, while large radii are harmful: at $\epsilon = 1$ the adversary concentrates on a single group ($\rho^*_{\mathrm{Architecture}} = 9.0$) and overall reward drops to $0.534$, below standard fine-tuning, with no worst-group benefit. 
Overall, moderate radii give the best trade-off, and the robustness radius should be selected carefully.

\begin{table}[H]
\caption{Ablation of the robustness radius ($\epsilon$) for
text-to-image generation, with $\alpha = 10^{-2}$. Standard fine-tuning
attains worst-group $-0.100$, group average $0.547$, and overall
$0.641_{\pm 0.067}$.}
\label{tab:t2i-eps}
\centering
\begin{tabular}{ccccc}
\toprule
$\epsilon$ & $D_{\mathrm{KL}}(w^*\|w^0)$ & Worst group & Group average & Overall average \\
\midrule
0.01 & 0.010 & $-0.052$ & 0.533 & $0.629_{\pm 0.046}$ \\
0.05 & 0.048 & $\mathbf{-0.008}$ & $\mathbf{0.579}$ & $\mathbf{0.672}_{\pm 0.042}$ \\
0.1  & 0.094 & $-0.039$ & 0.575 & $0.664_{\pm 0.060}$ \\
0.25 & 0.226 & $-0.047$ & 0.496 & $0.582_{\pm 0.043}$ \\
0.4  & 0.354 & $-0.035$ & 0.484 & $0.553_{\pm 0.104}$ \\
1.0  & 0.837 & $-0.102$ & 0.466 & $0.534_{\pm 0.064}$ \\
\bottomrule
\end{tabular}
\end{table}

\paragraph{Ablations on $\alpha$.}
To examine sensitivity to the strength of KL regularization, we vary $\alpha$ from $10^{-2}$ to $10^{-1}$ while keeping $\epsilon = 0.05$ fixed.  Because $\alpha$ enters both the group-weight stage and fine-tuning, the nominal baseline is retrained at each $\alpha$.  As shown in Table~\ref{tab:t2i-alpha}, the rewards of both methods decrease monotonically as $\alpha$ increases: standard fine-tuning falls from $0.641$ at $\alpha = 10^{-2}$ to $0.439$ at $\alpha = 10^{-1}$, since stronger regularization keeps the generator closer to the pretrained model and suppresses the reward gains of fine-tuning.  \AlgNameShort improves over its matched nominal baseline at every $\alpha$, but the advantage shrinks to $+0.013$ at $\alpha = 10^{-1}$, where the heavily regularized fine-tuning leaves little room for group reweighting to act.  We therefore use $\alpha = 10^{-2}$ in the main experiments.

\begin{table}[H]
\caption{Ablation of the KL coefficient ($\alpha$) for text-to-image
generation, with $\epsilon = 0.05$.  }
\label{tab:t2i-alpha}
\centering
\begin{tabular}{cccc}
\toprule
$\alpha$ & Standard FT & \AlgNameShort ($\epsilon = 0.05$) & $\Delta$ \\
\midrule
$10^{-1}$ & 0.439 & 0.452 & $+0.013$ \\
$0.032$   & 0.461 & 0.534 & $+0.073$ \\
$10^{-2}$ & 0.641 & $\mathbf{0.672}$ & $+0.031$ \\
\bottomrule
\end{tabular}
\end{table}

\clearpage
\newpage
\subsection{Protein Sequence Design}
\label{app:protein_design}

\subsubsection{Task, Data, and Structural Groups}

Following \citet{wang2025drakes}, we fine-tune a pretrained inverse-folding model to improve the predicted stability of sequences generated for a fixed protein backbone. We use the Megascale-derived benchmark \citep{tsuboyama2023megascale} distributed with DRAKES, following ProteinDPO preprocessing \citep{widatalla2024proteindpo}.

The original data split contains 339 training, 10 validation, and 12 test backbones, with sequence lengths of 33--74 residues. The test split contains only seven backbones with $\beta$-strands and five helix-only backbones. To make the evaluation more robust and obtain larger per-group evaluation sets, we hold out 50 training backbones stratified by structural group, and combine them with the original test split. The resulting training set contains 289 backbones: 217 with $\beta$-strands (75.1\%) and 72 helix-only (24.9\%), which closely preserves the original training proportions. The pooled evaluation set contains 62 backbones: 45 with $\beta$-strands (72.6\%) and 17 helix-only (27.4\%). The ten original validation backbones remain separate and are used for hyperparameter selection.

We partition backbones using the Dictionary of Protein Secondary Structure (DSSP) \citep{kabsch1983dssp}: Backbones with positive recorded strand content form the \emph{With $\beta$-strands} group, and the remainder form the \emph{Helix-only} group, which also permits loops and turns. Helical hydrogen bonds are local along the sequence, whereas sheets connect separate segments, imposing different sequence and packing constraints \citep{kabsch1983dssp,koga2012principles}. Secondary-structure composition also underlies established classifications such as CATH \citep{orengo1997cath}. In comparison, our binary partition is a simpler distinction rather than an exact reproduction of its classes.

\subsubsection{Post-training Setup}


All methods start from DRAKES' released masked discrete diffusion model, built on ProteinMPNN \citep{dauparas2022proteinmpnn}, with three encoder and three decoder layers. We reuse its frozen reward predictor, which estimates $\Delta\Delta G(x,s)=\Delta G(x,s)-\Delta G(x_{\mathrm{ref}},s)$ relative to the backbone's reference sequence. Under the dataset's convention, larger values indicate greater predicted stability. Rewards are used directly without normalization or clipping. DRAKES enables reward backpropagation through discrete generation using a straight-through Gumbel--Softmax relaxation. 
We use this trajectory-regularized solver with our group-scaled reward and backpropagate reward gradients through the last 25 denoising steps.
Full hyperparameter settings are listed in \cref{tab:protein_training}. All methods are trained on four NVIDIA GH200 GPUs. 

During training, we sample backbones from the training set and generate one sequence per backbone at each iteration. For group-weighted methods, we multiply the reward by $\rho_g=w_g/w^0_{g}$ and leave the KL term unchanged. The pretrained reference and reward predictor remain frozen. These settings are shared across methods to match the generator training budget and ensure a fair comparison.

\AlgNameShort estimates its fixed group weights from 16 pretrained samples per training backbone, using within-backbone self-normalized importance sampling with $\alpha=10^{-3}$. We optimize over $\{w\in\Delta_G:D_{\mathrm{KL}}(w\Vert w_0)\leq\epsilon\}$ for $\epsilon\in\{0.05,0.1\}$. Starting at $w_0$, we run $T=30{,}000$ full-batch updates with step size $\eta=\sqrt{2\log(G)/(R^2T)}$, where $R=1+\max|r|$ is computed from cached rewards, and $G$ is the number of groups, i.e., $G = 2$. KL projection uses bisection with tolerance $10^{-8}$, and the final weights are calculated as the average over the last 80\% of iterations.

\begin{table}[t]
    \centering
    \caption{Post-training hyperparameters for protein sequence design.}
    \label{tab:protein_training}
    \small
    \begin{tabular}{lc}
        \toprule
        Setting & Value \\
        \midrule
        Training epochs & 300 \\
        Optimizer & Adam \\
        Learning rate & $3\times10^{-5}$ \\
        Weight decay & $10^{-4}$ \\
        Micro-batch size & 16 \\
        Gradient accumulation & 8 \\
        Gradient clipping & 1.0 \\
        KL coefficient ($\alpha$) & $10^{-3}$ \\
        Rollout grid & 50 \\
        Time interval & $[0.01,1]$ \\
        Sampling temperature & 0.1 \\
        Gumbel--Softmax temperature & 0.5 \\
        Backbone noise & 0.1 \\
        \bottomrule
    \end{tabular}
\end{table}

\begin{figure}[t]
    \centering
    \includegraphics[width=\linewidth]{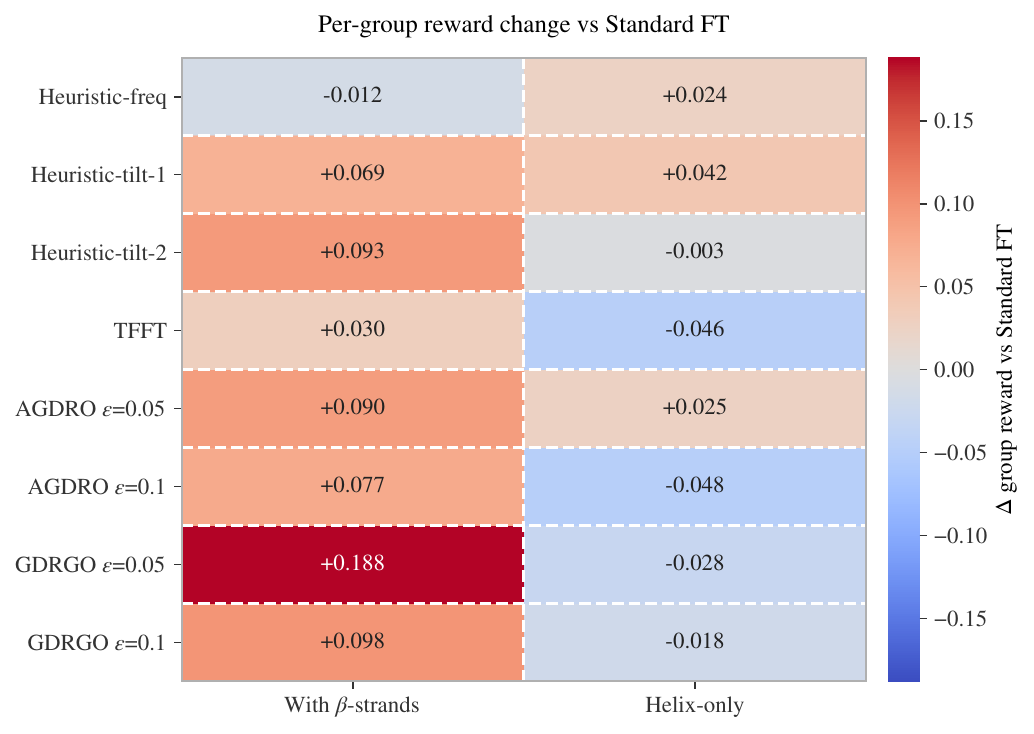}
    \caption{
        Per-group reward changes relative to Standard FT. Rows show methods and columns show the two structural groups. Red indicates improvement and blue indicates a decrease. The results are reported as the average difference across 10 seeds.
    }
    \label{fig:app_heatmap_inverse_folding}
\end{figure}

\begin{figure}[t]
    \centering
    \includegraphics[width=\linewidth]{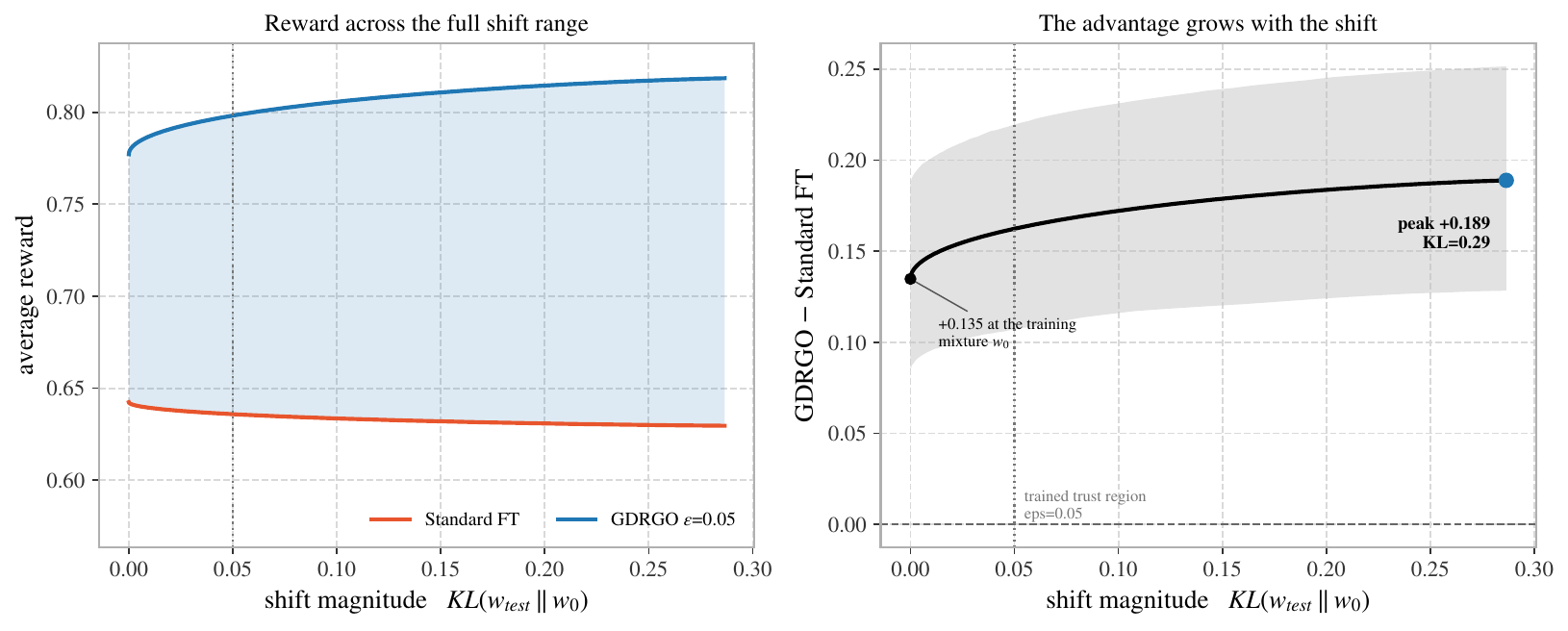}
    \caption{
        Overall reward under distribution shifts, as the test proportion of backbones with $\beta$-strands increases. Left: expected rewards obtained across test distributions. Right: \AlgNameShort ($\epsilon=0.05$) minus Standard FT, with a
        95\% confidence interval with 2,000 resamples. Dotted vertical lines mark the training uncertainty radius. The mean advantage grows from 0.135 to 0.189.
    }
    \label{fig:app_shift_inverse_folding}
\end{figure}

The baselines follow the preceding experiments. Heuristic-freq sets $w_g \propto 1/n_g$ with $n_g$ the training count of group $g$, normalized to sum to one. Heuristic-tilt uses $w_g\propto\exp(-c\widehat J_g^{\mathrm{pre}})$ for $c\in\{1,2\}$, normalized to sum to one across groups, with group rewards estimated from the same pretrained caches. AGDRO uses the same KL radii and projection as \AlgNameShort, with $K=1$ adversary update before each generator update. Each probe samples 16 backbones per group and four sequences per backbone. We searched over $R\in\{0.5,1,2,5,6\}$ in the step-size rule above and selected $R=0.5$, which achieved the highest worst-group reward. This gives a constant step size of $\eta_w=0.078494$.

TFFT replaces the reward with $-[t^\star-r]_+/\beta$, without group weighting. We searched over thresholds
$t^\star\in\{-1.2,-0.5,0.15,0.40,0.60,0.70,0.85\}$ and selected $t^\star=0.85$, which achieved
the highest worst-group reward, and report this configuration in \cref{tab:group_performance_ssbin_all10}. Its corresponding $\beta\approx0.92$ is estimated
as the fraction of cached pretrained rewards below the threshold.

\subsubsection{Evaluation}

For each method, we evaluate the final checkpoint for 10 training seeds, and generate ten sequences for each of the 62 test backbones. Backbone noise is disabled during evaluation, offline caching, and AGDRO probes. Following the original DRAKES recipe, we report the rewards for the separate evaluation oracle. The fine-tuning predictor was trained on the original training variants, whereas the evaluation predictor was trained on the combined original training, validation, and test variants.

The backbone split described above applies to fine-tuning, and we retain the released reward-predictor checkpoints. Gradient-based fine-tuning uses the frozen fine-tuning predictor, whereas reported rewards are computed with the separate frozen evaluation predictor. Our experiments therefore evaluate generated-sequence reward and sensitivity to structural-group proportions.

We average rewards across sequences within each backbone, then equally across backbones within each group and across training seeds. We select \textit{With $\beta$-strands} group as the worst group due to its lower reward under the pretrained model and standard fine-tuning. Group average gives equal weight to the two groups, and the overall average uses their test frequencies reported above. The reported standard deviation is computed across seeds for the overall average.

\subsubsection{Additional Results}
\label{app:protein_additional}

\paragraph{Group-wise gains and aggregate performance.}
\cref{fig:app_heatmap_inverse_folding} shows per-group reward changes relative to Standard FT, averaged over 10 training seeds. Heuristic-freq slightly reduces reward on With $\beta$-strands ($-0.012$) but improves Helix-only ($+0.024$). Heuristic-tilt-1 improves both groups, with gains of $+0.069$ and $+0.042$, respectively, while Heuristic-tilt-2 improves With $\beta$-strands ($+0.093$) and leaves Helix-only nearly unchanged ($-0.003$). TFFT gives a small increase on With $\beta$-strands ($+0.03$) but reduces helix-only reward ($-0.046$). AGDRO ($\epsilon=0.05$) and \AlgNameShort ($\epsilon=0.1$) yield similar gains on With $\beta$-strands, approximately $+0.090$ and $+0.098$, respectively. AGDRO also improves Helix-only ($+0.025$), whereas \AlgNameShort slightly lowers its reward ($-0.018$). At $\epsilon=0.1$, AGDRO improves With $\beta$-strands ($+0.077$) but lowers helix-only reward ($-0.048$). \AlgNameShort ($\epsilon=0.05$) achieves the largest improvement on With $\beta$-strands ($+0.188$), accompanied by a small decrease on Helix-only ($-0.028$).


\paragraph{Shifts toward the designated hard group.}
We further analyze how the observed group-wise gains translate into aggregate performance as the test distribution deviates from the training distribution. We gradually increase the proportion of backbones with $\beta$-strands from its training value of 75.1\% to 100\%, while keeping the distribution within each group fixed. Each curve uses group rewards averaged over ten shared training seeds on the 62 held-out backbones, with no additional training.

In \cref{fig:app_shift_inverse_folding}, we observe that as the proportion of backbones with $\beta$-strands increases, Standard FT's aggregate reward decreases while \AlgNameShort's increases, widening their mean gap from 0.135 to 0.189. This trend follows directly from \AlgNameShort's larger improvement on this group, and the curves visualize a consequence of the group-wise results.

\begin{table}[t]
    \centering
    \caption{
    Ablation of the robustness radius ($\epsilon$), with
    $\alpha=10^{-3}$. $w^\star_\beta$ denotes the learned weight assigned to the group with $\beta$-strands. The weights and KL divergences are reported for the first seed, and the rewards are reported across 10 seeds. $\pm$ denotes standard
    deviation across seeds.
    }
    \label{tab:ablation_eps_inverse_folding}
    \small
    \renewcommand{\arraystretch}{1.15}
    \setlength{\tabcolsep}{4pt}
    \begin{tabular}{l*{6}{c}}
        \toprule
        \multirow{2}{*}{$\epsilon$}
        & \multirow{2}{*}{$w^\star_\beta$}
        & \multirow{2}{*}{\makecell{$D_{\mathrm{KL}}$\\$(w^\star\Vert w_0)$}}
        & \multicolumn{2}{c}{Reward across two groups}
        & \multirow{2}{*}{\makecell{Group\\average}}
        & \multirow{2}{*}{\makecell{Overall\\average}} \\
        \cmidrule(lr){4-5}
        & & & With $\beta$-strands & Helix-only & & \\
        \midrule
        \addlinespace[2pt]
        0.001
        & 0.770 & 0.001 & 0.704 & 0.650 & 0.677
        & 0.689$_{\pm 0.107}$ \\

        0.005
        & 0.793 & 0.005 & 0.666 & \textbf{0.712} & 0.689
        & 0.679$_{\pm 0.116}$ \\

        0.01
        & 0.810 & 0.010 & 0.733 & 0.639 & 0.686
        & 0.707$_{\pm 0.091}$ \\

        0.05
        & 0.878 & 0.050 & \textbf{0.818} & 0.653 & \textbf{0.736}
        & \textbf{0.773}$_{\pm 0.045}$ \\

        0.1
        & 0.923 & 0.100 & 0.728 & 0.663 & 0.696
        & 0.711$_{\pm 0.057}$ \\

        0.15
        & 0.954 & 0.150 & 0.687 & 0.521 & 0.604
        & 0.642$_{\pm 0.097}$ \\

        0.2
        & 0.974 & 0.196 & 0.765 & 0.642 & 0.704
        & 0.731$_{\pm 0.085}$ \\

        0.25
        & 0.987 & 0.233 & 0.696 & 0.614 & 0.655
        & 0.674$_{\pm 0.093}$ \\

        0.3
        & 0.991 & 0.247 & 0.673 & 0.600 & 0.636
        & 0.653$_{\pm 0.095}$ \\
        \bottomrule
    \end{tabular}
\end{table}

\paragraph{Ablations on $\epsilon$.}
To examine sensitivity to the robustness radius, we compare \AlgNameShort across $\epsilon\in[0.001,0.3]$, with the default $\alpha=10^{-3}$. As shown in \cref{tab:ablation_eps_inverse_folding}, increasing the radius allows greater departure from the nominal group mixture. The learned weight on With $\beta$-strands group increases from 0.770 at $\epsilon=0.001$ to 0.991 at $\epsilon=0.3$.

The reported mean rewards vary non-monotonically with the radius. Among the tested settings, $\epsilon=0.05$ gives the highest reward on With $\beta$-strands (0.818), group average (0.736), and overall average (0.773), with a helix-only reward of 0.653. The highest helix-only reward occurs at $\epsilon=0.005$ (0.712). At larger radii, overall reward falls to 0.642 at $\epsilon=0.15$, rises to 0.731 at $\epsilon=0.2$, and falls to 0.653 at $\epsilon=0.3$. These results indicate sensitivity to the robustness radius and necessitate a careful selection of the robustness radius.

\begin{table}[t]
    \caption{Ablation of the KL coefficient ($\alpha$) for protein inverse folding, with $\epsilon = 0.05$. Results are reported as the mean overall reward over 10 seeds.}
    \label{tab:ablation_alpha_inverse_folding}
    \centering
    \begin{tabular}{cccc}
        \toprule
        $\alpha$ & Standard FT & \AlgNameShort ($\epsilon = 0.05$) & $\Delta$ \\
        \midrule
        $1$ & $-0.837$ & $-0.706$ & $+0.131$ \\
        $10^{-1}$ & $-0.653$ & $-0.629$ & $+0.024$ \\
        $10^{-2}$ & $-0.228$ & $-0.218$ & $+0.010$ \\
        $10^{-3}$ & 0.644 & $\mathbf{0.773}$ & $+0.129$ \\
        \bottomrule
    \end{tabular}
\end{table}





\paragraph{Ablations on $\alpha$.}
We further examine sensitivity to $\alpha$ over $\alpha\in\{10^{-3},10^{-2},10^{-1},1\}$, with $\epsilon=0.05$ fixed. As shown in \cref{tab:ablation_alpha_inverse_folding}, the reported mean rewards increase monotonically as $\alpha$ decreases, and \AlgNameShort outperforms standard fine-tuning at every $\alpha$. The setting $\alpha=10^{-3}$ achieves the highest reward. Overall reward decreases from 0.773 at $\alpha=10^{-3}$ to $-0.218$ at $\alpha=10^{-2}$, $-0.629$ at $\alpha=10^{-1}$, and $-0.706$ at $\alpha=1$. At the two largest coefficients, both group rewards fall below their pretrained values, which suggests that larger $\alpha$ increases the penalty for departing from the pretrained generator and can suppress fine-tuning gains.

%% file: ref.bib
@article{xu2023imagereward,
  title={Imagereward: Learning and evaluating human preferences for text-to-image generation},
  author={Xu, Jiazheng and Liu, Xiao and Wu, Yuchen and Tong, Yuxuan and Li, Qinkai and Ding, Ming and Tang, Jie and Dong, Yuxiao},
  journal={Advances in Neural Information Processing Systems},
  volume={36},
  pages={15903--15935},
  year={2023}
}

@inproceedings{rombach2022high,
  title={High-resolution image synthesis with latent diffusion models},
  author={Rombach, Robin and Blattmann, Andreas and Lorenz, Dominik and Esser, Patrick and Ommer, Bj{\"o}rn},
  booktitle={Proceedings of the IEEE/CVF conference on computer vision and pattern recognition},
  pages={10684--10695},
  year={2022}
}

@article{mohajerin2018data,
  title={Data-driven distributionally robust optimization using the {W}asserstein metric: Performance guarantees and tractable reformulations},
  author={Mohajerin Esfahani, Peyman and Kuhn, Daniel},
  journal={Mathematical Programming},
  volume={171},
  number={1},
  pages={115--166},
  year={2018},
  publisher={Springer}
}

@inproceedings{de2025flow,
  title={Flow Density Control: Generative Optimization Beyond Entropy-Regularized Fine-Tuning},
  author={De Santi, Riccardo and Vlastelica, Marin and Hsieh, Ya-Ping and Shen, Zebang and He, Niao and Krause, Andreas},
  booktitle={Advances in neural information processing systems},
  year = {2025}
}

@article{ramesh2024group,
  title={Group Robust Preference Optimization in Reward-free {RLHF}},
  author={Ramesh, Shyam Sundhar and Hu, Yifan and Chaimalas, Iason and Mehta, Viraj and Sessa, Pier Giuseppe and Bou Ammar, Haitham and Bogunovic, Ilija},
  journal={Advances in Neural Information Processing Systems},
  volume={37},
  pages={37100--37137},
  year={2024},
  url={https://arxiv.org/abs/2405.20304}
}

@article{namkoong2016stochastic,
  title={Stochastic gradient methods for distributionally robust optimization with f-divergences},
  author={Namkoong, Hongseok and Duchi, John C},
  journal={Advances in neural information processing systems},
  volume={29},
  year={2016}
}

@inproceedings{sagawa2019distributionally,
  title={Distributionally Robust Neural Networks for Group Shifts: On the Importance of Regularization for Worst-Case Generalization},
  author={Sagawa, Shiori and Koh, Pang Wei and Hashimoto, Tatsunori B and Liang, Percy},
  booktitle={International Conference on Learning Representations},
  year={2020},
  url={https://arxiv.org/abs/1911.08731}
}

@article{de2025provable,
  title={Provable maximum entropy manifold exploration via diffusion models},
  author={De Santi, Riccardo and Vlastelica, Marin and Hsieh, Ya-Ping and Shen, Zebang and He, Niao and Krause, Andreas},
  journal={arXiv preprint arXiv:2506.15385},
  year={2025}
}

@article{Kuhn_2025,
   title={Distributionally robust optimization},
   volume={34},
   ISSN={1474-0508},
   url={http://dx.doi.org/10.1017/S0962492924000084},
   DOI={10.1017/s0962492924000084},
   journal={Acta Numerica},
   publisher={Cambridge University Press (CUP)},
   author={Kuhn, Daniel and Shafiee, Soroosh and Wiesemann, Wolfram},
   year={2025},
   month=July, pages={579–804} }

@book{10.1093/acprof:oso/9780199535255.001.0001,
    author = {Boucheron, Stéphane and Lugosi, Gábor and Massart, Pascal},
    title = {Concentration Inequalities: A Nonasymptotic Theory of Independence},
    publisher = {Oxford University Press},
    year = {2013},
    month = {02},
    isbn = {9780199535255},
    doi = {10.1093/acprof:oso/9780199535255.001.0001},
    url = {https://doi.org/10.1093/acprof:oso/9780199535255.001.0001},
}

@article{uehara2024fine,
  title={Fine-tuning of continuous-time diffusion models as entropy-regularized control},
  author={Uehara, Masatoshi and Zhao, Yulai and Black, Kevin and Hajiramezanali, Ehsan and Scalia, Gabriele and Diamant, Nathaniel Lee and Tseng, Alex M and Biancalani, Tommaso and Levine, Sergey},
  journal={arXiv preprint arXiv:2402.15194},
  year={2024}
}

@inproceedings{mohri2019agnostic,
  title={Agnostic federated learning},
  author={Mohri, Mehryar and Sivek, Gary and Suresh, Ananda Theertha},
  booktitle={International conference on machine learning},
  pages={4615--4625},
  year={2019},
  organization={PMLR}
}

@article{panaganti2026group,
  title={Group Distributionally Robust Optimization-Driven Reinforcement Learning for LLM Reasoning},
  author={Panaganti, Kishan and Liang, Zhenwen and Yu, Wenhao and Mi, Haitao and Yu, Dong},
  journal={arXiv preprint arXiv:2601.19280},
  year={2026},
  url={https://arxiv.org/abs/2601.19280}
}

@article{wang2026efficient,
  title={Efficient tail-aware generative optimization via flow model fine-tuning},
  author={Wang, Zifan and De Santi, Riccardo and Mo, Xiaoyu and Zavlanos, Michael M and Krause, Andreas and Johansson, Karl H},
  journal={arXiv preprint arXiv:2602.16796},
  year={2026},
  url={https://arxiv.org/abs/2602.16796}
}

@inproceedings{gao2023proteininvbench,
  title={{ProteinInvBench}: Benchmarking Protein Inverse Folding on Diverse Tasks, Models, and Metrics},
  author={Gao, Zhangyang and Tan, Cheng and Zhang, Yijie and Chen, Xingran and Wu, Lirong and Li, Stan Z.},
  booktitle={Advances in Neural Information Processing Systems},
  volume={36},
  year={2023},
  url={https://proceedings.neurips.cc/paper_files/paper/2023/hash/d73078d49799693792fb0f3f32c57fc8-Abstract-Datasets_and_Benchmarks.html}
}

@inproceedings{ho2020denoising,
  title={Denoising Diffusion Probabilistic Models},
  author={Ho, Jonathan and Jain, Ajay and Abbeel, Pieter},
  booktitle={Advances in Neural Information Processing Systems},
  volume={33},
  year={2020},
  url={https://arxiv.org/abs/2006.11239}
}

@inproceedings{song2021score,
  title={Score-Based Generative Modeling through Stochastic Differential Equations},
  author={Song, Yang and Sohl-Dickstein, Jascha and Kingma, Diederik P. and Kumar, Abhishek and Ermon, Stefano and Poole, Ben},
  booktitle={International Conference on Learning Representations},
  year={2021},
  url={https://arxiv.org/abs/2011.13456}
}

@inproceedings{austin2021structured,
  title={Structured Denoising Diffusion Models in Discrete State-Spaces},
  author={Austin, Jacob and Johnson, Daniel D. and Ho, Jonathan and Tarlow, Daniel and van den Berg, Rianne},
  booktitle={Advances in Neural Information Processing Systems},
  volume={34},
  year={2021},
  url={https://arxiv.org/abs/2107.03006}
}

@inproceedings{black2024training,
  title={Training Diffusion Models with Reinforcement Learning},
  author={Black, Kevin and Janner, Michael and Du, Yilun and Kostrikov, Ilya and Levine, Sergey},
  booktitle={International Conference on Learning Representations},
  year={2024},
  url={https://arxiv.org/abs/2305.13301}
}

@inproceedings{fan2023dpok,
  title={{DPOK}: Reinforcement Learning for Fine-tuning Text-to-Image Diffusion Models},
  author={Fan, Ying and Watkins, Olivia and Du, Yuqing and Liu, Hao and Ryu, Moonkyung and Boutilier, Craig and Abbeel, Pieter and Ghavamzadeh, Mohammad and Lee, Kangwook and Lee, Kimin},
  booktitle={Advances in Neural Information Processing Systems},
  volume={36},
  year={2023},
  url={https://arxiv.org/abs/2305.16381}
}

@inproceedings{clark2024directly,
  title={Directly Fine-Tuning Diffusion Models on Differentiable Rewards},
  author={Clark, Kevin and Vicol, Paul and Swersky, Kevin and Fleet, David J.},
  booktitle={International Conference on Learning Representations},
  year={2024},
  url={https://arxiv.org/abs/2309.17400}
}

@inproceedings{domingo2025adjoint,
  title={Adjoint Matching: Fine-tuning Flow and Diffusion Generative Models with Memoryless Stochastic Optimal Control},
  author={Domingo-Enrich, Carles and Drozdzal, Michal and Karrer, Brian and Chen, Ricky T. Q.},
  booktitle={International Conference on Learning Representations},
  year={2025},
  url={https://arxiv.org/abs/2409.08861}
}

@inproceedings{wang2025finetuning,
  title={Fine-Tuning Discrete Diffusion Models via Reward Optimization with Applications to {DNA} and Protein Design},
  author={Wang, Chenyu and Uehara, Masatoshi and He, Yichun and Wang, Amy and Biancalani, Tommaso and Lal, Avantika and Jaakkola, Tommi and Levine, Sergey and Wang, Hanchen and Regev, Aviv},
  booktitle={International Conference on Learning Representations},
  year={2025},
  url={https://arxiv.org/abs/2410.13643}
}

@inproceedings{wallace2024diffusion,
  title={Diffusion Model Alignment Using Direct Preference Optimization},
  author={Wallace, Bram and Dang, Meihua and Rafailov, Rafael and Zhou, Linqi and Lou, Aaron and Purushwalkam, Senthil and Ermon, Stefano and Xiong, Caiming and Joty, Shafiq and Naik, Nikhil},
  booktitle={Proceedings of the IEEE/CVF Conference on Computer Vision and Pattern Recognition},
  pages={8228--8238},
  year={2024},
  url={https://arxiv.org/abs/2311.12908}
}

@article{xie2023doremi,
  title={Doremi: Optimizing data mixtures speeds up language model pretraining},
  author={Xie, Sang Michael and Pham, Hieu and Dong, Xuanyi and Du, Nan and Liu, Hanxiao and Lu, Yifeng and Liang, Percy S and Le, Quoc V and Ma, Tengyu and Yu, Adams Wei},
  journal={Advances in Neural Information Processing Systems},
  volume={36},
  pages={69798--69818},
  year={2023}
}

@inproceedings{oren2019distributionally,
  title={Distributionally Robust Language Modeling},
  author={Oren, Yonatan and Sagawa, Shiori and Hashimoto, Tatsunori B. and Liang, Percy},
  booktitle={Proceedings of the 2019 Conference on Empirical Methods in Natural Language Processing and the 9th International Joint Conference on Natural Language Processing},
  year={2019},
  url={https://arxiv.org/abs/1909.02060}
}

@article{domingo2024adjoint,
  title={Adjoint matching: Fine-tuning flow and diffusion generative models with memoryless stochastic optimal control},
  author={Domingo-Enrich, Carles and Drozdzal, Michal and Karrer, Brian and Chen, Ricky TQ},
  journal={arXiv preprint arXiv:2409.08861},
  year={2024}
}

@inproceedings{zheng2026diffusionnft,
  title={Diffusionnft: Online diffusion reinforcement with forward process},
  author={Zheng, Kaiwen and Chen, Huayu and Ye, Haotian and Wang, Haoxiang and Zhang, Qinsheng and Jiang, Kai and Su, Hang and Ermon, Stefano and Zhu, Jun and Liu, Ming-Yu},
  booktitle={International Conference on Learning Representations},
  volume={2026},
  pages={134129--134150},
  year={2026}
}

@inproceedings{wang2025drakes,
  title={Fine-tuning discrete diffusion models via reward optimization with applications to dna and protein design},
  author={Wang, Chenyu and Uehara, Masatoshi and He, Yichun and Wang, Amy and Lal, Avantika and Jaakkola, Tommi and Levine, Sergey and Regev, Aviv and Wang, Hanchen and Biancalani, Tommaso},
  booktitle={International Conference on Learning Representations},
  volume={2025},
  pages={47871--47899},
  year={2025}
}

@article{tsuboyama2023megascale,
  title={Mega-scale experimental analysis of protein folding stability in biology and design},
  author={Tsuboyama, Kotaro and Dauparas, Justas and Chen, Jonathan and Laine, Elodie and Mohseni Behbahani, Yasser and Weinstein, Jonathan J and Mangan, Niall M and Ovchinnikov, Sergey and Rocklin, Gabriel J},
  journal={Nature},
  volume={620},
  number={7973},
  pages={434--444},
  year={2023},
  publisher={Nature Publishing Group UK London}
}

@article{kabsch1983dssp,
  title={Dictionary of protein secondary structure: pattern recognition of hydrogen-bonded and geometrical features},
  author={Kabsch, Wolfgang and Sander, Christian},
  journal={Biopolymers: Original Research on Biomolecules},
  volume={22},
  number={12},
  pages={2577--2637},
  year={1983},
  publisher={Wiley Online Library}
}

@article{koga2012principles,
  title={Principles for designing ideal protein structures},
  author={Koga, Nobuyasu and Tatsumi-Koga, Rie and Liu, Gaohua and Xiao, Rong and Acton, Thomas B and Montelione, Gaetano T and Baker, David},
  journal={Nature},
  volume={491},
  number={7423},
  pages={222--227},
  year={2012},
  publisher={Nature Publishing Group UK London}
}

@article{orengo1997cath,
  title={CATH--a hierarchic classification of protein domain structures},
  author={Orengo, Christine A and Michie, Alex D and Jones, Susan and Jones, David T and Swindells, Mark B and Thornton, Janet M},
  journal={Structure},
  volume={5},
  number={8},
  pages={1093--1109},
  year={1997},
  publisher={Elsevier}
}

@article{widatalla2024proteindpo,
  title={Aligning protein generative models with experimental fitness via direct preference optimization},
  author={Widatalla, Talal and Rafailov, Rafael and Hie, Brian},
  journal={bioRxiv},
  pages={2024--05},
  year={2024},
  publisher={Cold Spring Harbor Laboratory}
}

@article{dauparas2022proteinmpnn,
  title={Robust deep learning--based protein sequence design using ProteinMPNN},
  author={Dauparas, Justas and Anishchenko, Ivan and Bennett, Nathaniel and Bai, Hua and Ragotte, Robert J and Milles, Lukas F and Wicky, Basile IM and Courbet, Alexis and de Haas, Rob J and Bethel, Neville and others},
  journal={Science},
  volume={378},
  number={6615},
  pages={49--56},
  year={2022},
  publisher={American Association for the Advancement of Science}
}
